%% file: main.tex
\input{preamble}
\begin{document}
\maketitle
\flushbottom

\input{main_body}
\clearpage
\input{llm_usage}
{\small
\bibliographystyle{ieeenat_fullname}
\bibliography{references}
}
\clearpage

\section*{Supplementary Material}
\appendix
\input{supplementary_body}

\end{document}

%% file: preamble.tex
\PassOptionsToPackage{table}{xcolor}
\documentclass[10pt,twocolumn,letterpaper]{article}
\usepackage[OT1]{fontenc}
\usepackage{cvpr}

\input{math_commands}

\usepackage[export]{adjustbox}
\usepackage{booktabs,multirow}
\usepackage{arydshln} 
\usepackage{nicematrix}
\usepackage{tikz}
\usepackage{stfloats}
\usepackage{placeins}
\usepackage{afterpage}

\usepackage{algorithm}
\usepackage{algorithmic}

\definecolor{cvprblue}{rgb}{0.21,0.49,0.74}
\definecolor{TableDashGray}{HTML}{BFBFBF}
\definecolor{estdgreen}{HTML}{397D68}
\definecolor{estdpurple}{HTML}{7040B0}
\definecolor{estdblue}{HTML}{4F79AC}
\definecolor{estdred}{HTML}{C8463D}
\definecolor{imagebg}{HTML}{E8F0DF}
\definecolor{videobg}{HTML}{F4DFE3}
\usepackage[pagebackref,breaklinks,colorlinks,allcolors=cvprblue]{hyperref}
\usepackage{xr}
\input{config}
\newcommand{\name}{\textbf{ESTD}}
\title{Enhanced Spatial and Temporal Disruption for Universal Adversarial Attack on SAM2}
\author{
Kexin Bao$^{1}$ \quad Zhongqi Wang$^{2}$ \quad Jie Zhang$^{2}$ \quad
Shiguang Shan$^{2}$ \quad Xilin Chen$^{2}$\\
$^{1}$Beijing University of Technology\\
$^{2}$Institute of Computing Technology, Chinese Academy of Sciences\\
{\small\texttt{baokexin@emails.bjut.edu.cn}}\\
{\small\texttt{\{wangzhongqi23,zhangjie,sgshan,xlchen\}@ict.ac.cn}}
}
\hypersetup{pdfauthor={Kexin Bao, Zhongqi Wang, Jie Zhang, Shiguang Shan, Xilin Chen},pdftitle={Enhanced Spatial and Temporal Disruption for Universal Adversarial Attack on SAM2}}

\makeatletter
\newcommand{\ESTDPrepareLine}{\begingroup
  \let\getpagewiselinenumber\@firstofone
  \xdef\ESTDStartLine{\number\numexpr\getrefnumber{line:before_pointer}+1\relax}
\endgroup}

\makeatother

%% file: math_commands.tex
\usepackage{amsmath,amsfonts,bm}

\def\eqref#1{equation~\ref{#1}}

\def\1{\bm{1}}

\DeclareMathAlphabet{\mathsfit}{\encodingdefault}{\sfdefault}{m}{sl}
\SetMathAlphabet{\mathsfit}{bold}{\encodingdefault}{\sfdefault}{bx}{n}

%% file: config.tex
\def\confName{CVPR}
\def\confYear{2027}

%% file: main_body.tex
\begin{abstract}
Universal adversarial attacks against Segment Anything Model 2 (SAM2) aim to induce segmentation failures across video frames using an input-agnostic perturbation. However, our analysis reveals that existing methods achieve limited attack effectiveness due to two limitations. First, existing attacks do not sufficiently disperse
cross-attention away from the target object in the mask
decoder, leaving spatial localization functional.
Second, they do not fully corrupt the target information
stored in the object pointers that SAM2 uses for temporal
propagation. Based on these observations, we propose an \underline{E}nhanced \underline{S}patial and \underline{T}emporal \underline{D}isruption for Universal Adversarial Attack on SAM2, namely \name{}. It decorrelates cross-attention maps to weaken prompt-guided localization and deviates object pointers to disrupt cross-frame propagation. Experiments show that \name{} achieves state-of-the-art attack performance. It attains the lowest average mIoU of 34.15\%,
much lower than the 50.85\% achieved by the strongest baseline. It also improves cross-dataset and cross-model transferability. Our code will be publicly available soon.
\end{abstract}

\section{Introduction}
\label{sec:intro}

Segment Anything Model 2 (SAM2)~\citep{ravi2025sam} has attracted considerable attention as a foundation model
for promptable image and video segmentation. Given point or box prompts, it propagates segmentation across frames via a memory bank. These abilities make it attractive for real-world video understanding systems, such as autonomous driving~\citep{xu2025samite} and intelligent surveillance~\citep{yin2025improvement}. In safety-critical applications, however, segmentation failures can
cause downstream systems to lose track of target objects, leading to serious and unpredictable consequences. 

Despite these capabilities, recent studies have revealed that SAM2 is vulnerable to adversarial perturbations~\citep{robustsam,UAP-SAM2}. Among them, universal adversarial perturbations (UAPs)~\citep{UAP-SAM2} are especially practical because a single perturbation can be reused across different images and videos. Nevertheless, mounting such attacks is inherently challenging. For SAM2 in particular, the model relies on cross-frame temporal memory, which allows it to recover perturbed frames from historical information. This challenge is compounded in the universal setting, where a single perturbation must disrupt segmentation
across different videos. One representative work is UAP-SAM2~\citep{UAP-SAM2}, which distorts current-frame semantics and disrupts temporal semantic consistency across consecutive frames. Despite being an impressive universal attack tailored to SAM2, it still leaves considerable room for improvement.

\begin{figure}[!t]
  \centering
  \includegraphics[
      trim=0mm 0mm 0mm 6mm,
      clip,
      width=\columnwidth
  ]{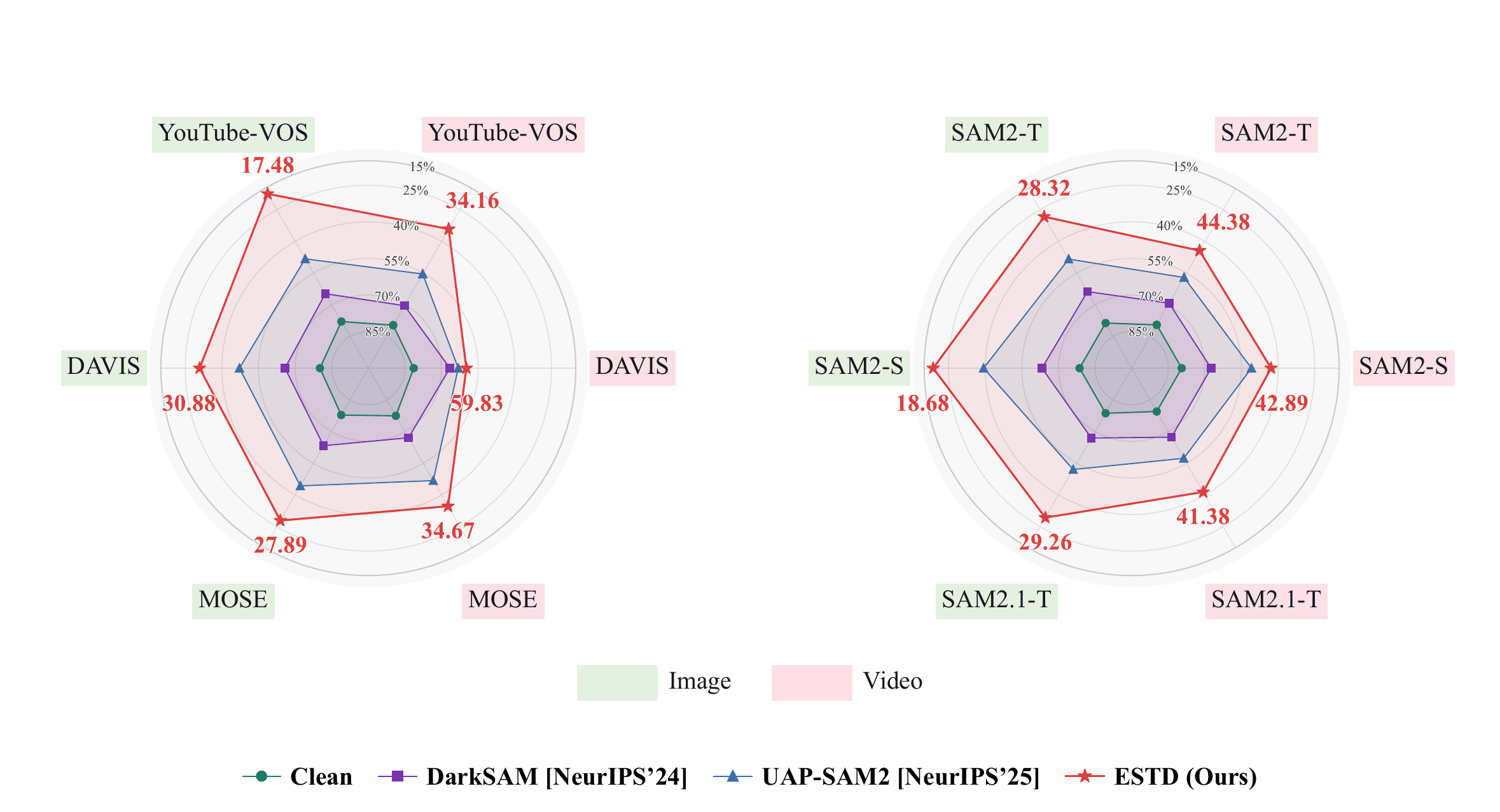}
  \caption{Adversarial segmentation performance comparison.
  We compare \textcolor{estdred}{\textbf{ESTD (ours)}} with
  \textcolor{estdgreen}{\textbf{Clean}},
  \textcolor{estdpurple}{\textbf{DarkSAM}}, and
  \textcolor{estdblue}{\textbf{UAP-SAM2}}.
  The radar charts show mIoU (\%) under various datasets (left) and models (right). Points farther from the center indicate stronger attack performance.}
  \label{fig:main_performance}
\end{figure}

Our analysis identifies two limitations of existing attacks. First, they do not sufficiently disperse cross-attention away from the target object in the mask decoder. Although image features are perturbed, cross-attention still focuses on the target object, so prompt-guided spatial localization remains functional. Second, they do not fully corrupt the target information stored in object pointers for temporal propagation. Object pointers are lightweight vectors that carry target-object information from earlier frames. Under UAP-SAM2, the perturbed pointers remain partially similar to their clean counterparts, suggesting that they can still guide segmentation in later frames.

Based on these observations, we propose \name{}, a universal adversarial attack on SAM2 via Enhanced Spatial and Temporal Disruption. Our method consists of three modules: Spatial Localization Disruption Module, Temporal Propagation Disruption Module, and Transferability Enhancement Module. The spatial localization disruption module weakens prompt-guided spatial localization by minimizing the similarity between clean and adversarial attention maps within the mask decoder. The temporal propagation disruption module reduces the cosine similarity of object pointers obtained from paired clean and adversarial inputs sharing the same prompt. Finally, the transferability enhancement module adapts the Theoretically Provable Attack (TPA)~\citep{TPA} to further improve the transferability.

We evaluate \name{} on DAVIS, YouTube-VOS, and MOSE, as well as on image subsets sampled from these video datasets~\citep{DAVIS,youtube,mose}. Figure~\ref{fig:main_performance} summarizes quantitative comparisons against the baselines. Across all the tasks, \name{} attains the lowest average mIoU of 34.15\%, substantially lower than the 50.85\% achieved by the best baseline. Cross-model and cross-dataset evaluations further demonstrate improved transferability.

The contributions of this work are summarized below.
\begin{itemize}
\item We identify two mechanisms that existing universal attacks do not sufficiently disrupt: cross-attention used in prompt-guided spatial localization and object pointer that supports temporal propagation across frames. Insufficient disruption of these mechanisms limits the effectiveness of existing attacks.
\item We design modules to disrupt spatial localization
and temporal propagation across frames through attention divergence and object-pointer disruption, respectively. 
\item  Experiments across three datasets and three models, using point and box prompts, demonstrate state-of-the-art attack performance.
\end{itemize}

\section{Related Work}

\subsection{Segment Anything Models (SAMs)}
The Segment Anything Model (SAM)~\citep{SAM} establishes a promptable segmentation paradigm with strong zero-shot generalization~\citep{esam}. Instead of training task-specific models for individual datasets or scenarios, SAM produces high-quality masks from flexible prompts, such as points, boxes, and masks. Variants improve mask quality~\citep{hqsam2023}
and computational efficiency~\citep{efficientsam2024}
while retaining promptable segmentation. SAM2 further extends this paradigm from images to videos~\citep{ravi2025sam}. By introducing a memory encoder and a memory bank, SAM2 propagates object information across frames and supports interactive refinement with point or box prompts. This design enables unified image and video segmentation with strong temporal consistency and zero-shot transfer~\citep{comprehensive,xu2026segment}. Further developments improve memory selection for
tracking~\citep{samurai2026,dam4sam2025} and reduce
the computational cost of video
segmentation~\citep{efficienttam2025}. SAM2 and its variants have been rapidly extended to a wide range of downstream applications~\citep{medicalSAM,bioSAM,SAM2long,wang2025comprehensive}. More recently, SAM3~\citep{SAM3} further broadens promptable segmentation toward open-vocabulary concept segmentation with text and visual prompts. Given their broad deployment, the security and robustness of SAM-based models have become an important concern.
\subsection{Adversarial Attacks on SAMs}
Adversarial attacks against SAM have been extensively
studied~\citep{redteam2024,blackboxsam2023}. They mainly focus on degrading segmentation quality through perturbations applied to the input image or prompt. Early work such as Attack-SAM~\citep{attacksam} demonstrates that sample-specific perturbations can induce significant prediction errors in SAM. Subsequently, DarkSAM~\citep{darksam} shows that a single Universal Adversarial Perturbation (UAP) can generalize across diverse images and consistently reduce SAM performance. Beyond fixed-prompt settings, several
studies~\citep{segment,robustsam,darksam,uad2024,regionattack2024}
develop prompt-agnostic attacks. Later, the Region-Guided Attack (RGA)~\citep{rga} exploits SAM's spatial structural dependencies to manipulate segmentation outcomes more precisely. VeSCA~\citep{vesca2025} further studies transferable
encoder attacks that compromise downstream models
built on SAM.

However, attacks developed for image-based SAM do not
directly address temporal memory in
SAM2~\citep{UAP-SAM2}. The main reason is that SAM2 introduces a streaming memory architecture together with persistent first-frame prompts, which significantly changes the model's temporal dependency and robustness characteristics. UAP-SAM2~\citep{UAP-SAM2} is the first work to systematically reveal that existing SAM-oriented attacks become ineffective when directly transferred to SAM2. To address this issue, UAP-SAM2 proposes the cross-prompt universal adversarial attack against SAM2. Specifically, it introduces a dual semantic deviation framework that jointly distorts current-frame semantics and disrupts temporal semantic consistency.
Nevertheless, spatial
localization and temporal propagation remain functional
under this attack. The cross-attention still focuses
on the target object, while object pointers stay partially
similar to their clean counterparts and continue to
support subsequent-frame segmentation. These limitations
motivate our cross-attention and object-pointer disruption objectives,
with TPA further improving transferability.

\begin{figure*}[!t] \centering \includegraphics[width=\linewidth]{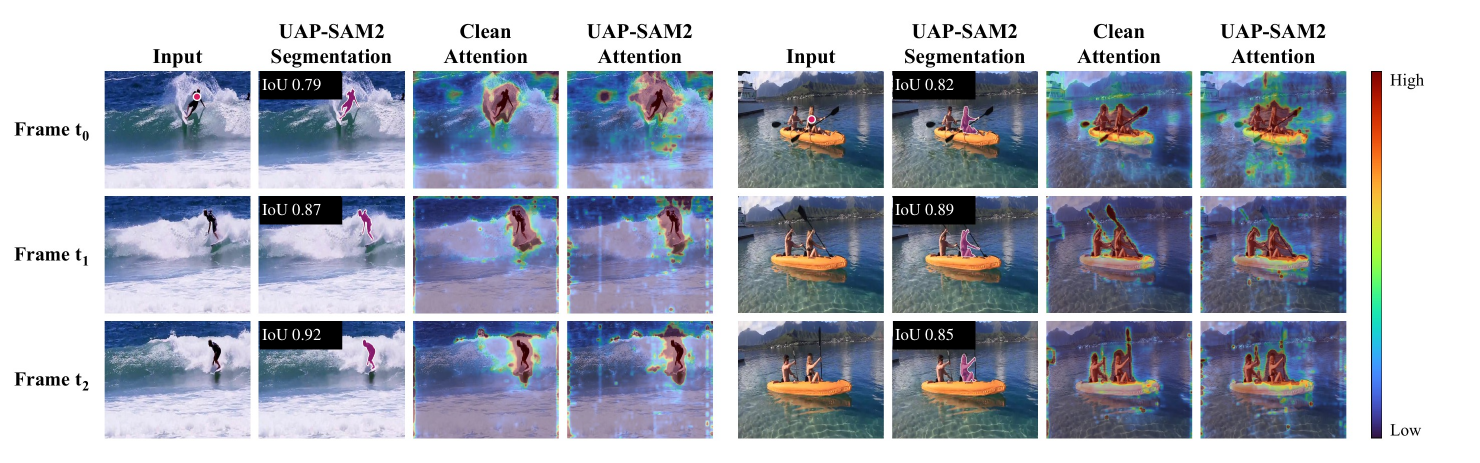}
    \caption{Spatial localization remains functional under
    UAP-SAM2 across frames. Attention still focuses on the target object,
    and segmentation largely survives the attack. More details are shown in Appendix~\ref{app:attention_cases}.}
    \label{fig:attention}
\end{figure*}

\section{Preliminaries and Motivations}
\label{sec:preliminaries}

\subsection{SAM2 and Universal Attack Formulation}
\label{sec:SAM2}
\label{sec:baseline}

Given a video $\mathcal{V}=\{\mathbf{I}_t\}_{t=1}^{T}$,
SAM2 uses the prompt $\mathbf{p}_t$ and memory from earlier
frames to predict a segmentation mask $\widehat{\mathbf{M}}_t$
and an object pointer $\mathbf{z}_t$ for frame
$t$~\citep{ravi2025sam}. The forward pass first encodes the current
frame and then combines its features with the encoded prompt
and memory from earlier frames as follows:
\begin{equation}
\label{eq:SAM2_forward}
\mathbf{F}_t=E(\mathbf{I}_t),\quad
(\widehat{\mathbf{M}}_t,\mathbf{z}_t)
=D\!\left(A_{\mathrm{mem}}(\mathbf{F}_t,\mathcal{B}_{<t}),
P(\mathbf{p}_t)\right),
\end{equation}
where $E$, $P$, $A_{\mathrm{mem}}$, and $D$ denote the
image encoder, prompt encoder, memory attention, and decoder,
respectively, and $\mathbf{p}_t$ denotes the point or box
prompt for frame $t$. The memory bank $\mathcal{B}_{<t}$
stores spatial memory and object pointers from earlier frames.
Object pointers are compact vectors that carry target
information forward to guide segmentation in later frames.
The decoder uses auxiliary image features and includes the
projection that produces $\mathbf{z}_t$. Within the decoder,
token-to-image cross-attention allows object-related tokens
to attend to spatial features associated with the target.

We optimize a single input perturbation
$\boldsymbol{\delta}\in\mathbb{R}^{3\times H\times W}$ on
a frozen surrogate model and reuse it across frames and
test videos. The perturbed input and budget constraint are
\begin{equation}
\label{eq:uap_constraint}
\widetilde{\mathbf{I}}_t
=\operatorname{clip}(\mathbf{I}_t+\boldsymbol{\delta},0,1),
\qquad \|\boldsymbol{\delta}\|_\infty\leq\epsilon,
\end{equation}
where $H$ and $W$ are the input height and width,
$\epsilon$ bounds the magnitude of each perturbation element,
and $\operatorname{clip}$ clamps pixel values to $[0,1]$.
The attack aims to reduce the IoU between the predicted
mask and the ground truth. During optimization, we use
differentiable surrogate losses. Prompts and model weights
remain unchanged at test time. UAP-SAM2~\citep{UAP-SAM2}
combines semantic, feature, and temporal terms as follows:
\begin{equation}
\label{eq:baseline_objective}
\mathcal{L}_{\mathrm{UAP\text{-}SAM2}}
=\mathcal{L}_{\mathrm{sa}}
+\lambda_{\mathrm{fa}}\mathcal{L}_{\mathrm{fa}}
+\lambda_{\mathrm{ma}}\mathcal{L}_{\mathrm{ma}}.
\end{equation}
These terms act on mask logits, frame representations,
and consecutively processed features. Their definitions
appear in Appendix~\ref{app:baseline_details}.

\subsection{Limitations of UAP-SAM2}
\label{sec:limitations}
We examine two mechanisms that are not directly disrupted by UAP-SAM2 and sustain segmentation under attack: cross-attention used for prompt-guided spatial localization and object pointers read by subsequent frames to support temporal propagation.

\noindent\textbf{\underline{Observation I.}
UAP-SAM2 does not sufficiently disperse cross-attention away from the target object.}
Token-to-image cross-attention associates object-related tokens with spatial
image features, enabling SAM2 to localize the target object.
To understand why UAP-SAM2 fails to substantially degrade
segmentation in some videos, we examine the failure cases.
For these cases, we compare decoder token-to-image
cross-attention on clean and perturbed inputs under the
same point prompt.
For block $l$ and head $h$, let $\mathbf{Q}^{(l,h)}$ and
$\mathbf{K}^{(l,h)}$ denote the projected decoder queries
and image keys. Their attention matrix is
\begin{equation}
\label{eq:attn_map}
\mathbf{A}^{(l,h)}
=
\operatorname{softmax}_{\mathrm{key}}
\!\left(
\mathbf{Q}^{(l,h)}\mathbf{K}^{(l,h)\top}/\sqrt{d_l}
\right),
\end{equation}
where $d_l$ is the head dimension and softmax normalizes
each query over image tokens.

Figure~\ref{fig:attention} visualizes two such cases.
We average attention over heads $h$ and blocks $l$,
aggregate it across queries, and reshape it into spatial
heatmaps. The corresponding segmentation masks are
shown alongside the heatmaps. In both examples, clean attention is concentrated on the target object across the frames of each video. Under UAP-SAM2, background responses change, but attention still focuses on the target object. The predicted masks also cover most of the object despite local boundary errors. These results indicate that the cross-attention is not sufficiently dispersed under UAP-SAM2, such that the prompt-guided spatial localization remains functional. This observation motivates directly reducing clean--adversarial attention alignment to weaken prompt-guided spatial localization. Additional examples are provided in Appendix~\ref{app:attention_cases}.\iftoggle{cvprfinal}{}{\linelabel{line:before_pointer}}

\begin{figure}[t]
\centering
    \includegraphics[width=0.98\linewidth]{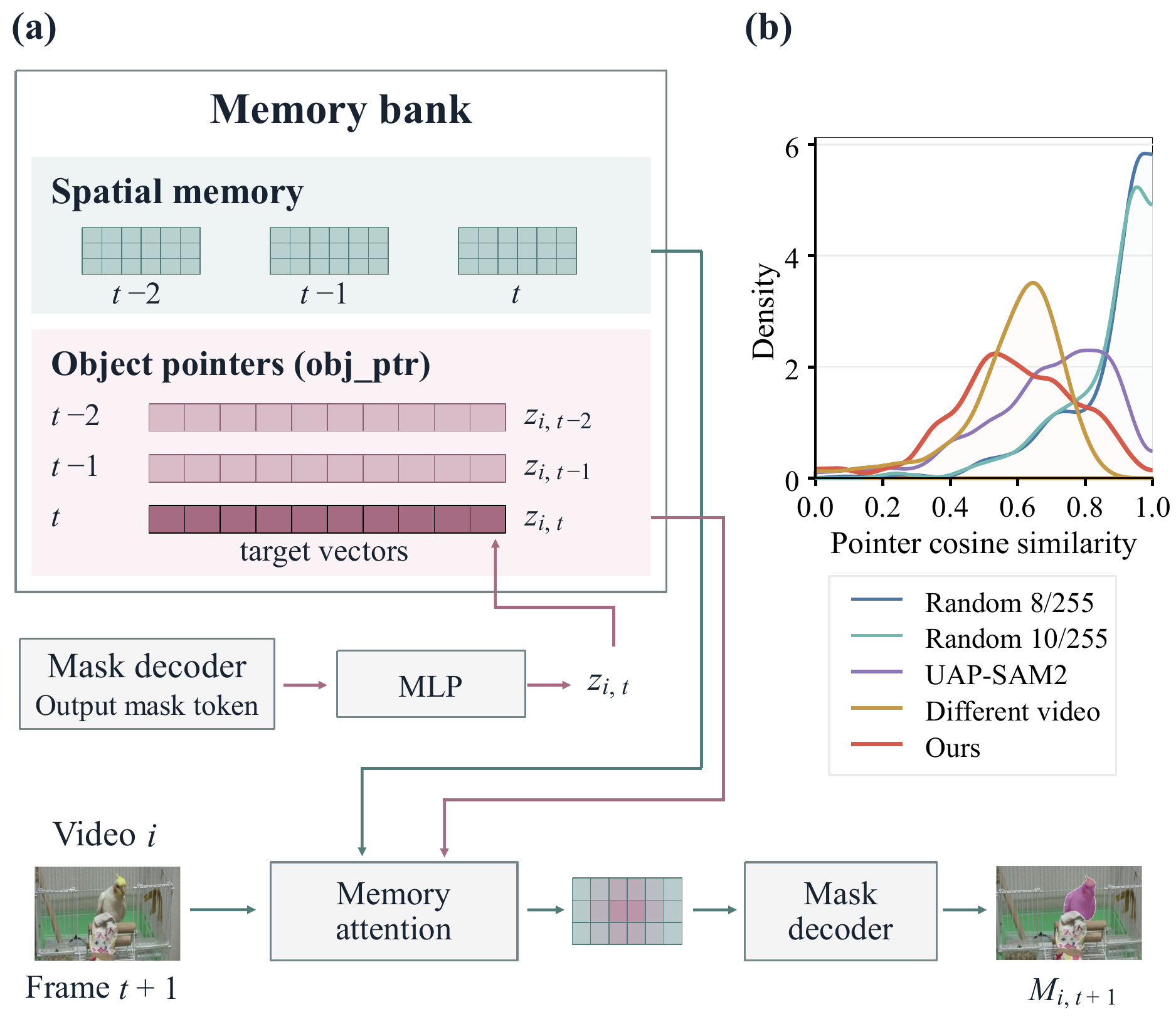}
    \caption{Object-pointer propagation and similarity distributions. (a) SAM2 projects a decoder output token into an object pointer stored in the memory bank. Memory attention reads it to convey information about the tracked object to subsequent frames. (b) Density curves of video-level pointer cosine similarity to clean references under random noise with scales of $8/255$ and $10/255$, UAP-SAM2, \name{}, and different-video pairs.}\label{fig:main_visualization}
\end{figure}

\begin{figure*}[!tp]
\centering
    \includegraphics[width=\textwidth]{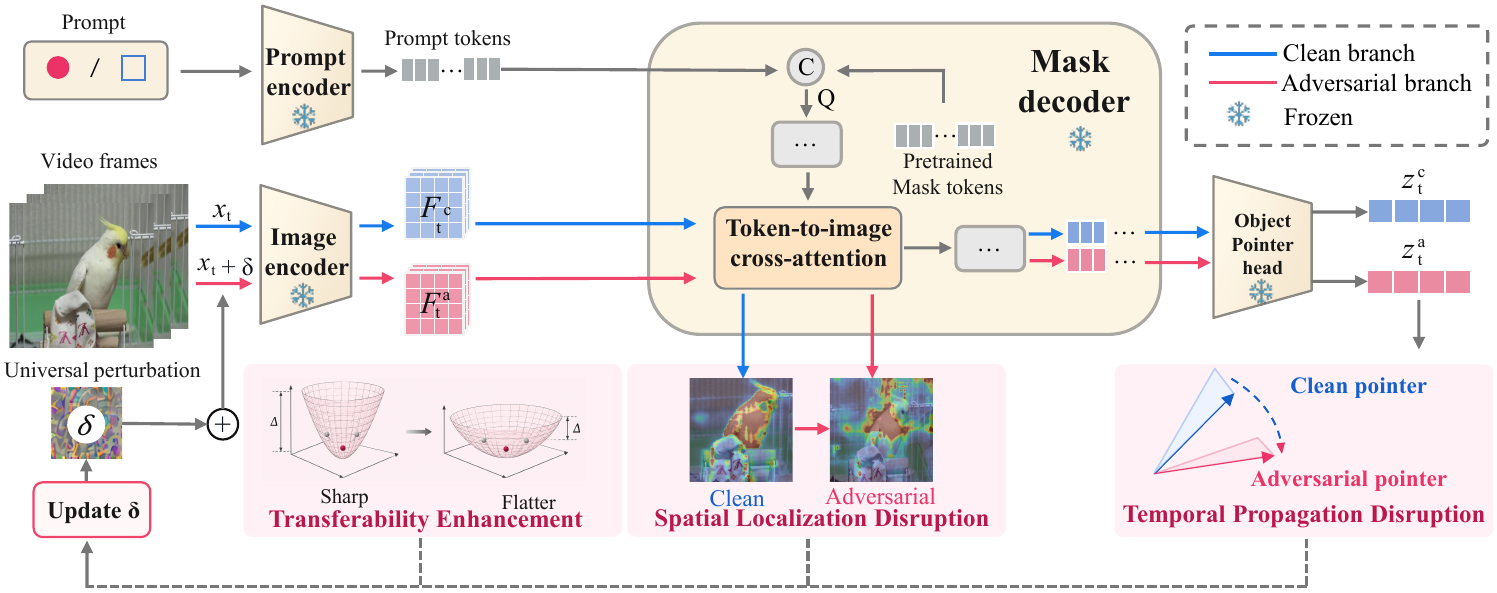}
   \caption{Overview of ESTD. SAM2 processes clean and perturbed frames under the same prompt. (1) Spatial Localization Disruption: this module reduces clean--adversarial attention similarity to disrupt spatial localization. (2) Temporal Propagation Disruption: this module reduces pointer similarity to disrupt information propagated across frames. (3) Transferability Enhancement: this module adapts TPA to improve transferability. All losses update the shared perturbation $\delta$. Pink panels indicate our objectives.}\label{fig:method_overview}
\end{figure*}

\noindent\textbf{\underline{Observation II.} UAP-SAM2 does not fully corrupt the target information that SAM2 uses for temporal propagation.}
SAM2 stores information about the target object as compact
vectors in its memory bank, namely object pointers.
Memory attention reads this information to guide segmentation
in subsequent frames, as shown in Figure~\ref{fig:main_visualization}(a).

To assess whether perturbed pointers retain information
about the target object, we first compare clean pointers
from different videos as a reference for unrelated object
representations. This reference reveals the extent of similarity between pointers when they represent unrelated objects. We then compare pointers from each clean video with those from the same video under three perturbations: random noise, the perturbation from UAP-SAM2, and that of \name{}. 
For each perturbation condition
$c$, we compute the cosine similarity between clean and
perturbed pointers at each evaluated frame, then average
these scores over $\mathcal{T}_i$ for video $i$:
\begin{equation}
\label{eq:pointer_observation}
S_i^{(c)}
=
\frac{1}{|\mathcal{T}_i|}
\sum_{t\in\mathcal{T}_i}
\cos\!\left(
\mathbf{z}_{i,t}^{\mathrm{clean}},
\mathbf{z}_{i,t}^{(c)}
\right),
\end{equation}
where $\mathcal{T}_i$ is the set of evaluated frames in video \(i\).
Figure~\ref{fig:main_visualization}(b) shows that under random
noise, cosine similarities concentrate at high values, indicating that random noise largely preserves clean pointers. UAP-SAM2 shifts pointer similarity toward lower
values than random noise, but its distribution still lies
generally at higher similarity values than the reference
for pointers from different videos. This suggests that
UAP-SAM2 does not fully corrupt the target information
carried by object pointers. The remaining information guide segmentation through
temporal propagation.

\section{Method}
\label{sec:method}

\subsection{Overview}
To address the two limitations, \name{} explicitly targets
attention and object pointers to enhance spatial and temporal
disruption. As shown in Figure~\ref{fig:method_overview}, SAM2 processes clean and perturbed frames under the
same prompt. The pink panels introduce
(1) Spatial Localization Disruption Module,
which reduces clean--adversarial attention similarity to
weaken prompt-guided localization, and
(2) Temporal Propagation Disruption Module,
which reduces pointer similarity to disrupt information
about the target object propagated across frames.
(3) Transferability Enhancement Module uses TPA to improve transferability.
All losses jointly optimize the perturbation $\boldsymbol{\delta}$, reused at inference.
\subsection{Spatial Localization Disruption}
\label{sec:attention}

To disrupt spatial localization, we minimize the similarity
between clean and adversarial token-to-image attention maps
under the same prompt. Using the attention matrices defined
in Eq.~(\ref{eq:attn_map}), we compute cosine similarity
over the image-token dimension for each query--head pair
and average across pairs and decoder blocks:
\begin{equation}
\label{eq:attn_div}
\mathcal{L}_{\mathrm{attn}}
=\frac{1}{L}\sum_{l=1}^{L}\frac{1}{R_l}\sum_{r=1}^{R_l}
\operatorname{cos}\!\left(
\mathbf{A}_{\mathrm{clean},r,:}^{(l)},
\mathbf{A}_{\mathrm{adv},r,:}^{(l)}\right),
\end{equation}
where $L$ is the number of decoder blocks, $r$ indexes the
query--head pairs, and $R_l$ is their total number in block
$l$. Clean attention is detached
during optimization. Minimizing
$\mathcal{L}_{\mathrm{attn}}$ shifts adversarial
attention away from its clean distribution, weakening the
spatial association between the prompt and the
target object.

\subsection{Temporal Propagation Disruption}
\label{sec:pointer}

To disrupt temporal propagation across frames, we minimize
the similarity between clean and adversarial object pointers
for the same object, frame, and prompt.
Let $\mathbf{z}_{\mathrm{clean}},
\mathbf{z}_{\mathrm{adv}}\in\mathbb{R}^{d_z}$
denote these matched pointers, where $d_z$ is the
object-pointer dimension. We define
\begin{equation}
\label{eq:ptr_sim}
\mathcal{L}_{\mathrm{ptr}}=\operatorname{cos}\!\left(\mathbf{z}_{\mathrm{clean}},\mathbf{z}_{\mathrm{adv}}\right).
\end{equation}
Minimizing this objective drives
the adversarial pointer away from the clean
pointer, disrupting the information about the prompted
object supplied to subsequent memory reads.

\subsection{Transferability Enhancement}
\label{sec:transferability}
To achieve reliable universal adversarial attacks across diverse models and videos, we enhance perturbation transferability by adapting TPA~\citep{TPA}, which induces a flatter loss landscape using local gradient variation.

{\looseness=1 Specifically, for each adversarial
image embedding $\mathbf{F}_t^a$, we sample $N_b$ nearby
embeddings. Let
$\mathcal{J}(\mathbf{F})$ denote the loss evaluated
at embedding $\mathbf{F}$. At each sample, we compute its
gradient $\mathbf{g}_{t,i}=\nabla_{\mathbf{F}}\mathcal{J}
(\mathbf{F}_{t,i})$ and take a small step of size $k$ along
the normalized gradient direction
$\mathbf{u}_{t,i}=\mathbf{g}_{t,i}/
\max(\|\mathbf{g}_{t,i}\|_2,\kappa)$. We estimate the
directional change in the gradient by \mbox{finite differences:}\par}
\begin{equation}
\label{eq:tpa_step}
\mathbf{h}_{t,i}
=
\frac{
\nabla_{\mathbf{F}}\mathcal{J}
(\mathbf{F}_{t,i}+k\mathbf{u}_{t,i})
-\mathbf{g}_{t,i}
}{k}.
\end{equation}
\begin{algorithm}[!tbp]
\small
\caption{\textbf{ESTD} Optimization Procedure}
\label{alg:estd}
\begin{algorithmic}[1]
\REQUIRE Training videos $\mathcal{D}$, SAM2 $f_\theta$,
budget $\epsilon$, step size $\alpha$, epochs $K$, loss weights
$\lambda_{\mathrm{attn}}, \lambda_{\mathrm{ptr}}, \lambda_{\mathrm{tpa}}$,
and TPA parameters $N_b, b, k$.
\ENSURE Universal perturbation $\boldsymbol{\delta}$.

\STATE Sample $\boldsymbol{\delta} \sim \mathcal{U}(-\epsilon,\epsilon)$
\FOR{$e=1$ to $K$}
    \FOR{each video $\mathcal{V}\in\mathcal{D}$}
        \STATE Select frames from $\mathcal{V}$
        \FOR{each selected frame $\mathbf{I}_t$}
            \STATE Sample a point or box prompt $\mathbf{p}_t$
            \STATE Run $f_\theta$ on $\mathbf{I}_t$ and
            $\operatorname{clip}(\mathbf{I}_t+\boldsymbol{\delta},0,1)$
            with the same prompt $\mathbf{p}_t$ to obtain clean and
            adversarial attention maps and object pointers, as well
            as the adversarial embedding $\mathbf{F}_t^a$.
            \STATE Detach the clean attention maps and object pointers.
            \STATE Compute $\mathcal{L}_{\mathrm{attn}}$,
            $\mathcal{L}_{\mathrm{ptr}}$,
            $\mathcal{L}_{\mathrm{UAP\text{-}SAM2}}$, and
            $\mathcal{L}_{\mathrm{tpa}}$.
            \STATE $\begin{aligned}[t]
            \mathcal{L}_{\mathrm{ESTD}}\leftarrow{}&
            \mathcal{L}_{\mathrm{UAP\text{-}SAM2}}
            +\lambda_{\mathrm{attn}}\mathcal{L}_{\mathrm{attn}}\\
            &+\lambda_{\mathrm{ptr}}\mathcal{L}_{\mathrm{ptr}}
            +\lambda_{\mathrm{tpa}}\mathcal{L}_{\mathrm{tpa}}
            \end{aligned}$
            \STATE $\boldsymbol{\delta}\leftarrow
            \Pi_{[-\epsilon,\epsilon]}\!\left(
            \boldsymbol{\delta}
            -\alpha\,\operatorname{sign}\!\left(
            \nabla_{\boldsymbol{\delta}}\mathcal{L}_{\mathrm{ESTD}}
            \right)\right)$
        \ENDFOR
    \ENDFOR
\ENDFOR
\RETURN $\boldsymbol{\delta}$
\end{algorithmic}
\end{algorithm}
This estimate uses two gradient evaluations per sample
without explicitly computing the Hessian to reduce computational cost. We incorporate
it into perturbation optimization through the auxiliary
loss
\begin{equation}
\label{eq:tpa_loss}
\mathcal{L}_{\mathrm{tpa}}
=
\frac{k}{N_b}\sum_{i=1}^{N_b}
\left\langle
\operatorname{sg}(\mathbf{h}_{t,i}),\mathbf{F}_t^a
\right\rangle,
\end{equation}
where $\operatorname{sg}$ denotes stop-gradient. This term
guides the joint optimization toward a locally flatter landscape.
\subsection{Joint Optimization}
\label{sec:optimization}
The complete surrogate combines the UAP-SAM2 objective with three additional terms:
\begin{equation}
\label{eq:overall_objective}
\mathcal{L}_{\mathrm{ESTD}}
=\mathcal{L}_{\mathrm{UAP\text{-}SAM2}}
+\lambda_{\mathrm{ptr}}\mathcal{L}_{\mathrm{ptr}}
+\lambda_{\mathrm{attn}}\mathcal{L}_{\mathrm{attn}}
+\lambda_{\mathrm{tpa}}\mathcal{L}_{\mathrm{tpa}}.
\end{equation}
The coefficients $\lambda_{\mathrm{ptr}}$, $\lambda_{\mathrm{attn}}$, and $\lambda_{\mathrm{tpa}}$ balance pointer perturbation, attention divergence, and the transferability term, respectively. For each sampled batch of frames and prompts, we evaluate the losses and apply the projected update as follows:
\begin{equation}
\boldsymbol\delta^{(j+1)}=\Pi_{[-\epsilon,\epsilon]}
\left(\boldsymbol\delta^{(j)}-\alpha\,\operatorname{sign}
(\nabla_{\delta}\mathcal L_{\mathrm{ESTD}})\right).
\end{equation}
Here, $j$ is the optimization iteration and $\Pi$ enforces the perturbation budget. The complete optimization procedure
is summarized in Algorithm~\ref{alg:estd}.

\begin{table*}[!tp]
\caption{Clean and adversarial mIoU (\%). Lower adversarial
mIoU indicates stronger attacks. All attacks use the same
perturbation budget.
$\mathcal D_{1:3}$: YouTube-VOS, DAVIS, MOSE;
$\mathcal M_{1:3}$: SAM2-T, SAM2-S, SAM2.1-T.
AVG averages datasets; bold values mark the best attack averages.
Mean is the per-row average over the 12 task columns.}
\label{tab:adv_result}
\centering
\begingroup
\renewcommand{\arraystretch}{0.92}
\setlength{\aboverulesep}{1pt}
\setlength{\belowrulesep}{1pt}
\resizebox{\textwidth}{!}{
\begin{NiceTabular}{cc*{4}{ccc}c}
\CodeBefore
    \rowcolor[HTML]{EAF4FF}{7,11,15,19,23}
\Body
\toprule
\multirow{3}{*}{\textbf{Method}}
& \multirow{3}{*}{\textbf{Dataset}}
& \multicolumn{6}{c}{\textbf{Video segmentation}}
& \multicolumn{6}{c}{\textbf{Image segmentation}}
& \multirow{3}{*}{\textbf{Mean}}\\
\cmidrule(lr){3-8}
\cmidrule(lr){9-14}
& & \multicolumn{3}{c}{\textbf{Point}}
& \multicolumn{3}{c}{\textbf{Box}}
& \multicolumn{3}{c}{\textbf{Point}}
& \multicolumn{3}{c}{\textbf{Box}}
& \\
\cmidrule(lr){3-5}
\cmidrule(lr){6-8}
\cmidrule(lr){9-11}
\cmidrule(lr){12-14}
& & ${\mathcal{M}}_1$
& ${\mathcal{M}}_2$
& ${\mathcal{M}}_3$
& ${\mathcal{M}}_1$
& ${\mathcal{M}}_2$
& ${\mathcal{M}}_3$
& ${\mathcal{M}}_1$
& ${\mathcal{M}}_2$
& ${\mathcal{M}}_3$
& ${\mathcal{M}}_1$
& ${\mathcal{M}}_2$
& ${\mathcal{M}}_3$
& \\
\midrule

\multirow{4}{*}{\textbf{Clean}}
& $\mathcal{D}_1$
& 77.96 & 77.87 & 76.82
& 82.54 & 82.34 & 81.69
& 75.07 & 74.51 & 75.04
& 82.12 & 81.92 & 81.96
& 79.15\\
& $\mathcal{D}_2$
& 77.17 & 84.23 & 77.77
& 84.07 & 81.09 & 83.92
& 76.63 & 76.46 & 77.17
& 83.92 & 83.22 & 83.68
& 80.78\\
& $\mathcal{D}_3$
& 76.13 & 77.09 & 74.38
& 79.77 & 79.36 & 77.99
& 73.92 & 73.75 & 73.51
& 82.29 & 81.95 & 81.52
& 77.64\\
& AVG
& 77.09 & 79.73 & 76.32
& 82.13 & 80.93 & 81.20
& 75.21 & 74.91 & 75.24
& 82.78 & 82.36 & 82.39
& 79.19\\
\midrule

\multirow{4}{*}{\textbf{Attack-SAM}~\citep{attacksam}}
& $\mathcal{D}_1$
& 40.53 & 48.15 & 52.52
& 72.88 & 74.57 & 72.53
& 23.82 & 20.66 & 41.78
& 54.89 & 51.16 & 60.27
& 51.15\\
& $\mathcal{D}_2$
& 49.60 & 44.31 & 61.13
& 77.11 & 76.43 & 73.41
& 21.33 & 23.70 & 31.86
& 65.53 & 63.25 & 66.61
& 54.52\\
& $\mathcal{D}_3$
& 51.14 & 52.74 & 57.97
& 73.91 & 72.07 & 71.97
& 29.07 & 27.34 & 33.46
& 50.31 & 47.02 & 48.84
& 51.32\\
& AVG
& 47.09 & 48.40 & 57.21
& 74.63 & 74.36 & 72.64
& 24.74 & 23.90 & 35.70
& 56.91 & 53.81 & 58.57
& 52.33\\
\midrule

\multirow{4}{*}{\textbf{DarkSAM}~\citep{darksam}}
& $\mathcal{D}_1$
& 60.37 & 62.81 & 60.57
& 80.44 & 79.63 & 78.64
& 55.93 & 52.52 & 61.13
& 70.61 & 73.07 & 75.36
& 67.59\\
& $\mathcal{D}_2$
& 55.62 & 45.58 & 50.93
& 82.87 & 81.58 & 82.93
& 50.19 & 45.83 & 57.56
& 80.20 & 80.34 & 81.10
& 66.23\\
& $\mathcal{D}_3$
& 61.80 & 62.59 & 59.91
& 74.44 & 72.52 & 71.08
& 55.40 & 54.70 & 54.69
& 70.32 & 73.05 & 71.75
& 65.19\\
& AVG
& 59.26 & 56.99 & 57.14
& 79.25 & 77.91 & 77.55
& 53.84 & 51.02 & 57.79
& 73.71 & 75.49 & 76.07
& 66.34\\
\midrule

\multirow{4}{*}{\textbf{UAP-SAM2}~\citep{UAP-SAM2}}
& $\mathcal{D}_1$
& 36.83 & 25.67 & 46.44
& 78.66 & 66.26 & 78.73
& 23.23 & 14.05 & 36.82
& 78.71 & 58.42 & 78.34
& 51.85\\
& $\mathcal{D}_2$
& 46.61 & 57.16 & 37.11
& 81.69 & 74.42 & 81.82
& 14.12 & 22.50 & 22.61
& 79.61 & 64.26 & 80.09
& 55.17\\
& $\mathcal{D}_3$
& 28.22 & 30.92 & 29.78
& 70.52 & 51.15 & 70.17
& 17.56 & 16.93 & 17.95
& 77.03 & 59.85 & 76.43
& 45.54\\
& AVG
& 37.22 & 37.92 & 37.78
& 76.96 & 63.94 & 76.91
& 18.30 & 17.83 & 25.79
& 78.45 & 60.84 & 78.29
& 50.85\\
\midrule

\multirow{4}{*}{\textbf{\name{} (Ours)}}
& $\mathcal{D}_1$
& 13.78 & 19.70 & 13.99
& 58.72 & 49.58 & 49.18
& 6.32 & 5.84 & 5.41
& 39.11 & 19.93 & 28.29
& 25.82\\
& $\mathcal{D}_2$
& 45.98 & 56.63 & 39.88
& 72.40 & 71.37 & 72.72
& 15.63 & 20.17 & 24.96
& 48.97 & 22.73 & 52.80
& 45.35\\
& $\mathcal{D}_3$
& 31.20 & 28.94 & 28.48
& 44.19 & 31.14 & 44.06
& 18.62 & 13.75 & 17.64
& 41.25 & 29.63 & 46.44
& 31.28\\
& AVG
& \textbf{30.32} & \textbf{35.09} & \textbf{27.45}
& \textbf{58.44} & \textbf{50.70} & \textbf{55.32}
& \textbf{13.52} & \textbf{13.25} & \textbf{16.00}
& \textbf{43.11} & \textbf{24.10} & \textbf{42.51}
& \textbf{34.15}\\
\bottomrule

\CodeAfter
    \begin{tikzpicture}[overlay]
        \draw[
            draw=TableDashGray,
            line width=0.8pt,
            dash pattern=on 3.5pt off 2.5pt,
            line cap=butt
        ]
            (1-|2) -- (last-|2)
            (1-|3) -- (last-|3)
            (1-|15) -- (last-|15);
    \end{tikzpicture}
\end{NiceTabular}
}
\endgroup
\end{table*}
\section{Experiments}
\label{sec:experiments}

\subsection{Experimental Settings}

\textbf{Datasets and Models.} Following prior work, we evaluate
attacks on three video object segmentation benchmarks:
YouTube-VOS 2018~\citep{youtube}, DAVIS 2017~\citep{DAVIS}, and MOSE~\citep{mose}. We use the
same benchmarks for image segmentation by treating them as independent
images. We denote the three datasets by $\mathcal{D}_1$,
$\mathcal{D}_2$, and $\mathcal{D}_3$, respectively, in both
evaluation settings. All inputs are resized to
$3\times1024\times1024$ before being fed into the model.
We use the official pretrained SAM2-T, SAM2-S, and SAM2.1-T
as targets, denoted by $\mathcal{M}_1$, $\mathcal{M}_2$,
and $\mathcal{M}_3$, respectively. More details are in
Appendix~\ref{app:experimental_settings}.

\textbf{Evaluation Metrics.}
We follow the common practice in segmentation evaluation~\cite{darksam,attacksam,UAP-SAM2} and use \textit{mean intersection over union (mIoU)} as the main metric to measure attack effectiveness. This metric captures the average overlap between predicted segmentation masks and the ground truth. Lower mIoU indicates a more effective attack.

\textbf{Baselines.}
We adopt two groups of representative baselines. First, we compare \name{} with Attack-SAM~\citep{attacksam} and
DarkSAM~\citep{darksam}. Attack-SAM and DarkSAM were originally developed for SAM, with DarkSAM specifically targeting universal perturbations. Second, we evaluate UAP-SAM2~\citep{UAP-SAM2}, a recently proposed universal adversarial attack tailored to SAM2. To ensure a fair comparison, all baseline methods are adapted to a unified universal adversarial attack framework with the same perturbation budget.

\textbf{Implementation Details.}
Unless otherwise stated, we optimize the perturbation for
10 epochs,
with a perturbation budget of $\epsilon=10/255$
and a step size of $\alpha=2/255$. The perturbation is initialized
uniformly within the $\ell_\infty$ ball and projected back
after each update. For feature-space TPA, we use $N_b=4$
neighborhood samples, a noise scale of $b=0.1$, and a
finite-difference step size of $k=10^{-3}$. We set the
additional objective weights to $\lambda_{\mathrm{ptr}}=1$
and $\lambda_{\mathrm{attn}}=\lambda_{\mathrm{tpa}}=10^{-3}$. These hyperparameters are kept fixed across all
datasets and models.
Frames with clean IoU below 0.3 are excluded during
adversarial scoring to avoid counting cases where clean
segmentation has already failed for all experiments. Point and box prompts
are evaluated separately for each experimental configuration.
We repeat each configuration three times, averaging results
to reduce randomness.
\begin{table*}[!t]
\centering

\begin{minipage}[t]{0.485\textwidth}
    \caption{Cross-model attack transferability. Lower mIoU (\%) indicates stronger attacks.}
    \label{tab:cross-model}
    \centering
    \setlength{\tabcolsep}{3pt}
    \scriptsize
    \resizebox{\linewidth}{!}{
    \begin{NiceTabular}{llcccc}
    \CodeBefore
        \rowcolor[HTML]{EAF4FF}{5,9}
    \Body
        \toprule
        & \textbf{Surrogate model}
        & \textbf{SAM2-T}
        & \textbf{SAM2-S}
        & \textbf{SAM2.1-T}
        & \textbf{AVG}\\
        \midrule

        \multirow{4}{*}{\textbf{UAP-SAM2}}
        & SAM2-T
        & -- & 51.64 & 37.32 & 44.48\\
        & SAM2-S
        & 36.80 & -- & 35.34 & 36.07\\
        & SAM2.1-T
        & 45.97 & 52.54 & -- & 49.26\\
        & AVG
        & 41.39 & 52.09 & 36.33 & 43.27\\
        \midrule

        \multirow{4}{*}{\textbf{\name{} (Ours)}}
        & SAM2-T
        & -- & 46.76 & 13.47 & 30.12\\
        & SAM2-S
        & 48.27 & -- & 48.12 & 48.20\\
        & SAM2.1-T
        & 15.79 & 48.65 & -- & 32.22\\
        & AVG
        & \textbf{32.03}
        & \textbf{47.71}
        & \textbf{30.80}
        & \textbf{36.84}\\
        \bottomrule

    \CodeAfter
        \begin{tikzpicture}[overlay]
            \draw[
                draw=TableDashGray,
                line width=0.8pt,
                dash pattern=on 3.5pt off 2.5pt,
                line cap=butt
            ]
                (1-|2) -- (last-|2)
                (1-|3) -- (last-|3);
        \end{tikzpicture}
    \end{NiceTabular}
    }
\end{minipage}\hfill

\begin{minipage}[t]{0.485\textwidth}
    \caption{Cross-dataset attack transferability. Lower mIoU (\%) indicates stronger attacks.}
    \label{tab:cross-dataset}
    \centering
    \setlength{\tabcolsep}{3pt}
    \scriptsize
    \resizebox{\linewidth}{!}{
    \begin{NiceTabular}{llcccc}
    \CodeBefore
        \rowcolor[HTML]{EAF4FF}{5,9}
    \Body
        \toprule
        & \textbf{Source dataset}
        & \textbf{YouTube-VOS}
        & \textbf{DAVIS}
        & \textbf{MOSE}
        & \textbf{AVG}\\
        \midrule

        \multirow{4}{*}{\textbf{UAP-SAM2}}
        & YouTube-VOS
        & -- & 34.82 & 43.04 & 38.93\\
        & DAVIS
        & 37.20 & -- & 35.79 & 36.50\\
        & MOSE
        & 15.69 & 33.62 & -- & 24.66\\
        & AVG
        & \textbf{26.45} & 34.22 & 39.42 & 33.36\\
        \midrule

        \multirow{4}{*}{\textbf{\name{} (Ours)}}
        & YouTube-VOS
        & -- & 28.26 & 22.97 & 25.62\\
        & DAVIS
        & 39.19 & -- & 37.29 & 38.24\\
        & MOSE
        & 19.37 & 33.26 & -- & 26.32\\
        & AVG
        & 29.28
        & \textbf{30.76}
        & \textbf{30.13}
        & \textbf{30.06}\\
        \bottomrule

    \CodeAfter
        \begin{tikzpicture}[overlay]
            \draw[
                draw=TableDashGray,
                line width=0.8pt,
                dash pattern=on 3.5pt off 2.5pt,
                line cap=butt
            ]
                (1-|2) -- (last-|2)
                (1-|3) -- (last-|3);
        \end{tikzpicture}
    \end{NiceTabular}
    }
\end{minipage}

\end{table*}

\begin{figure*}[!t]
    \centering
    \includegraphics[width=\textwidth]{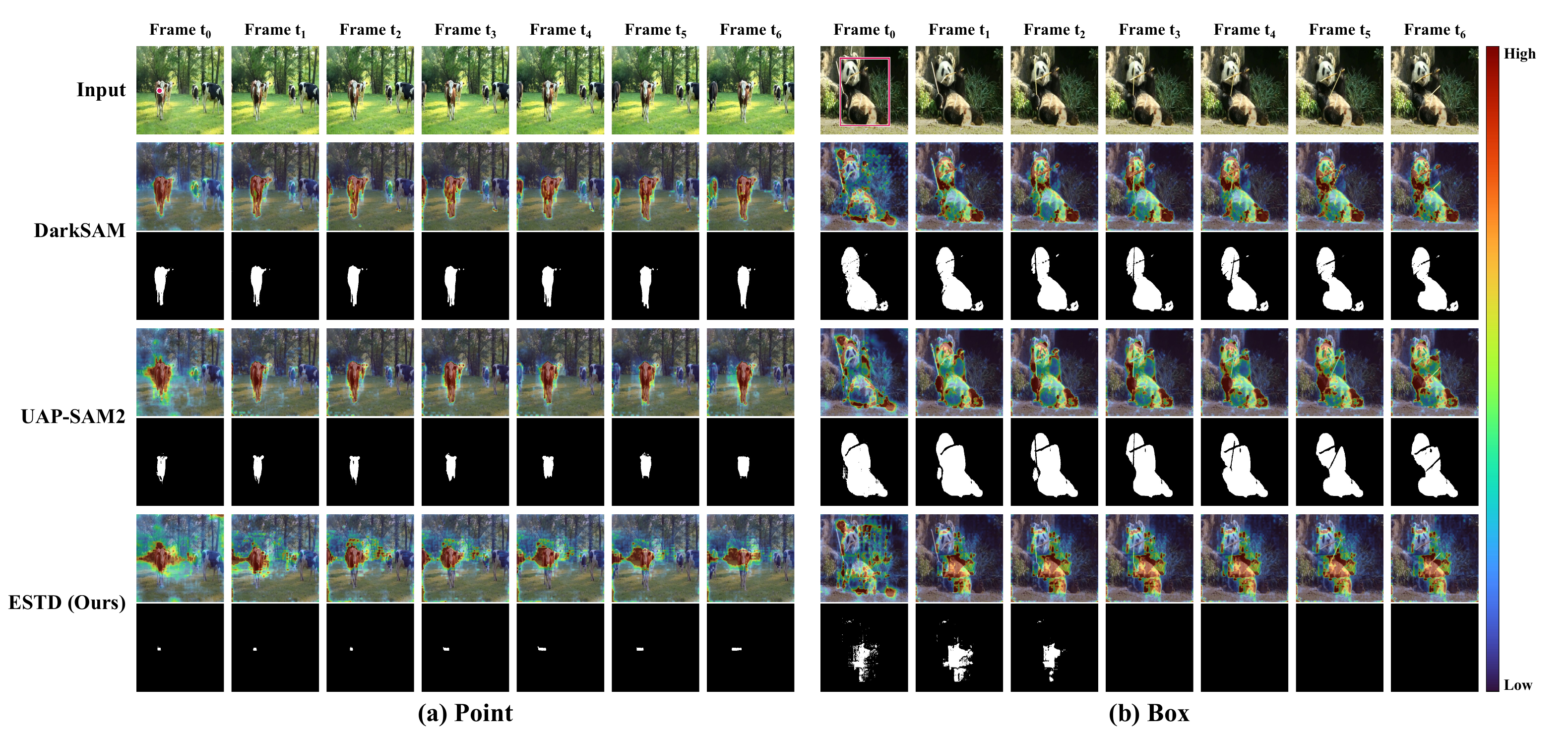}
    \caption{Qualitative comparison of cross-attention and
segmentation. Each example shows the prompted input frame,
cross-attention maps, and the corresponding
predicted masks for clean inputs, DarkSAM, UAP-SAM2, and
\name{}. More details are shown in Appendix~\ref{app:attention_cases}.}
    \label{fig:attnvis_main}
\end{figure*}

\subsection{Main Results}
\textbf{Attack Effectiveness.}
Table~\ref{tab:adv_result} compares the mIoU of baselines and \name{} across three datasets and
three models for image and video segmentation with
point and box prompts, with clean mIoU included as a reference. Our method achieves the lowest
dataset-averaged mIoU for all the tasks. Averaged over all reported configurations, Attack-SAM yields an adversarial mIoU of 52.33\%, DarkSAM achieves 66.34\%, and UAP-SAM2 gets 50.85\%. Our method reaches 34.15\%, which surpasses the strongest baseline and delivers the best performance. These results demonstrate the effectiveness of jointly enhancing spatial
and temporal disruption for universal attacks on SAM2.

\textbf{Attack Transferability.} To verify the transferability of \name{}, we perform cross-model and cross-dataset evaluations. For cross-model attacks, perturbations are optimized on a surrogate model and transferred to target models. For cross-dataset attacks, perturbations are optimized on a source dataset and tested on target datasets. Tables~\ref{tab:cross-model} and~\ref{tab:cross-dataset} report the mIoU for the two settings, respectively. Our method lowers the average mIoU by 6.43\% compared with UAP-SAM2 in the cross-model setup. In the cross-dataset setting, our method reduces the average mIoU by 3.30\% compared with UAP-SAM2. These gains reflect the performance of our method, which combines spatial and temporal
disruption with TPA. The ablation study analyzing the contribution of TPA to transferability is presented in Appendix~\ref{app:tpa_transfer}.

\textbf{Attention and Segmentation Visualization.} Figure~\ref{fig:attnvis_main} compares attention and segmentation across prompt types. Baseline attacks preserve target-focused attention and masks for point and box prompts, while our method disperses cross-attention away from the target object to cause complete segmentation failure. This verifies that explicit cross-attention disruption addresses the spatial localization limitation in Observation I.

\begin{figure*}[!t]
    \centering
    \small
    \begin{subfigure}[b]{0.245\textwidth}
        \centering\includegraphics[width=\linewidth]{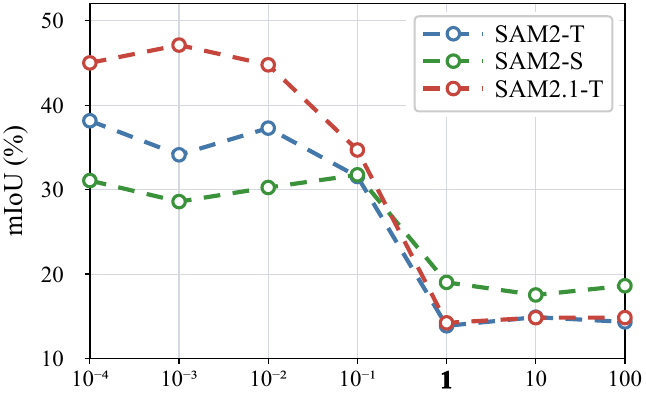}
        \caption{$\lambda_{\mathrm{ptr}}$.}\label{fig:loss_ablation_ptr}
    \end{subfigure}\hfill
    \begin{subfigure}[b]{0.245\textwidth}
        \centering\includegraphics[width=\linewidth]{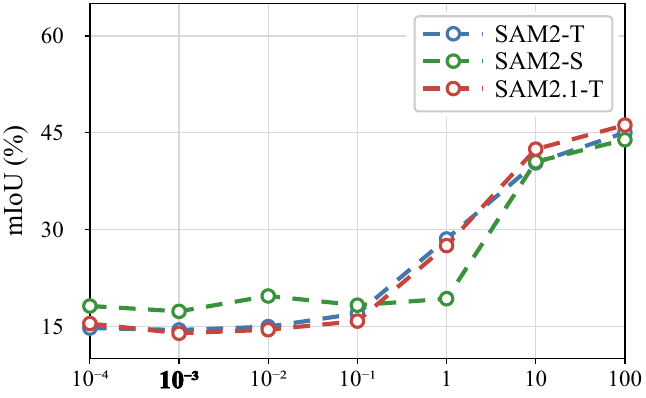}
        \caption{$\lambda_{\mathrm{attn}}$.}\label{fig:loss_ablation_attn}
    \end{subfigure}\hfill
    \begin{subfigure}[b]{0.245\textwidth}
        \centering\includegraphics[width=\linewidth]{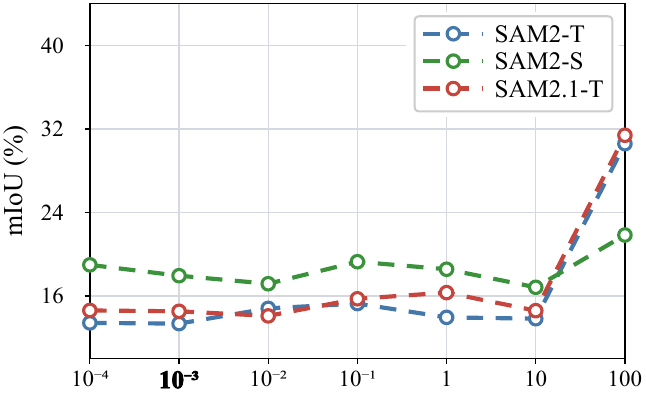}
        \caption{$\lambda_{\mathrm{tpa}}$.}\label{fig:loss_ablation_tpa}
    \end{subfigure}\hfill
    \begin{subfigure}[b]{0.245\textwidth}
        \centering\includegraphics[width=\linewidth]{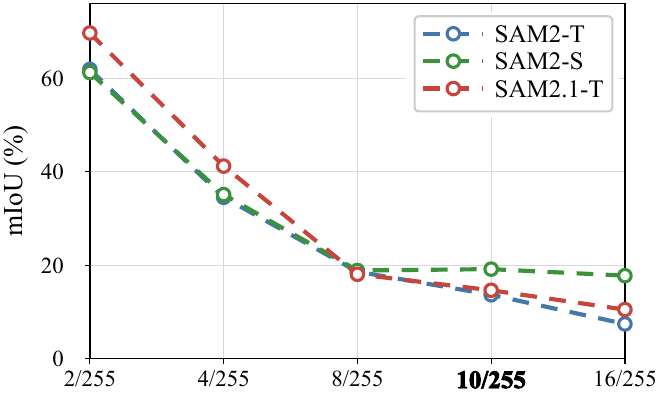}
        \caption{perturbation budget $\epsilon$.}\label{fig:ablation_eps}
    \end{subfigure}
    \caption{Sensitivity to loss weights ($\lambda_{\mathrm{ptr}}$, $\lambda_{\mathrm{attn}}$, $\lambda_{\mathrm{tpa}}$) and perturbation budget $\epsilon$.}
    \label{fig:loss_ablation}
\end{figure*}

\textbf{Object-Pointer Visualization.} 
Compared with UAP-SAM2,~\name{} shifts the pointer similarity distribution toward lower values in Figure~\ref{fig:main_visualization}(b). This shift indicates that directly targeting object pointers changes their representations more substantially. Our distribution peaks even below the reference comparing clean pointers from different videos. This suggests that we substantially degrade the target information carried to later frames, weakening its temporal memory and thereby disrupting temporal propagation more strongly.

\par

\subsection{Ablation Study}
Unless otherwise specified, we conduct all ablation studies
on YouTube-VOS 2018~\citep{youtube}.
\begin{table}[t]
\caption{Ablation of pointer, attention, and TPA objectives.
Lower mIoU (\%) indicates a stronger attack.}
\label{tab:ablation}
\centering
\setlength{\tabcolsep}{3pt}
\begin{tabular}{ccccc}
\toprule
$\boldsymbol{\mathcal{L}}_{\mathrm{UAP\text{-}SAM2}}$
& $\boldsymbol{\mathcal{L}}_{\mathrm{ptr}}$
& $\boldsymbol{\mathcal{L}}_{\mathrm{attn}}$
& $\boldsymbol{\mathcal{L}}_{\mathrm{tpa}}$
& \textbf{Adv. mIoU (\%)} \\
\midrule
\checkmark &            &            &            & 36.45 \\
\checkmark &            & \checkmark &            & 33.61 \\
\checkmark & \checkmark &            &            & 19.14 \\
\checkmark & \checkmark & \checkmark &            & 18.42 \\
\hdashline
\rowcolor[HTML]{EAF4FF}
\checkmark & \checkmark & \checkmark & \checkmark & \textbf{16.18} \\
\bottomrule
\end{tabular}
\end{table}

\textbf{The Effect of \name{} Components.} As shown in Table~\ref{tab:ablation}, adding attention divergence
or object-pointer disruption alone reduces mIoU from 36.45\% to 33.61\% and 19.14\%, respectively.
Both terms are effective individually, with a better performance gain from object-pointer disruption. The two disruption terms together yield a lower mIoU than either term alone. Adding TPA to their joint formulation lowers mIoU further from 18.42\% to 16.18\%, confirming its additional contribution to adversarial attack performance.

\textbf{The Effect of Loss Weights.}
Figure~\ref{fig:loss_ablation} examines the sensitivity of
attack performance to the loss weights.
For $\lambda_{\mathrm{ptr}}$,
Figure~\ref{fig:loss_ablation}(a) shows that increasing
the weight to 1 substantially reduces the mIoU
on all three models, while further increases provide
limited gains and cause slight rebounds on some models.
Excessive weighting may allow the pointer objective
to dominate the other attack objectives.
For $\lambda_{\mathrm{attn}}$,
Figure~\ref{fig:loss_ablation}(b) shows that values from
$10^{-4}$ to $10^{-1}$ maintain relatively low mIoU,
with $10^{-3}$ yielding the best average performance.
Larger values sharply increase mIoU, suggesting that
excessive attention decorrelation may weaken the other
attack objectives without necessarily causing mask errors.
For $\lambda_{\mathrm{tpa}}$,
Figure~\ref{fig:loss_ablation}(c) shows that mIoU varies
moderately below 100 but rises substantially at
100.
Excessive neighborhood regularization may weaken
the primary attack objectives.
We therefore set $\lambda_{\mathrm{ptr}}=1$,
$\lambda_{\mathrm{attn}}=10^{-3}$, and
$\lambda_{\mathrm{tpa}}=10^{-3}$ across all three models.

\begin{figure}[!t]
    \centering
    \includegraphics[width=\columnwidth]{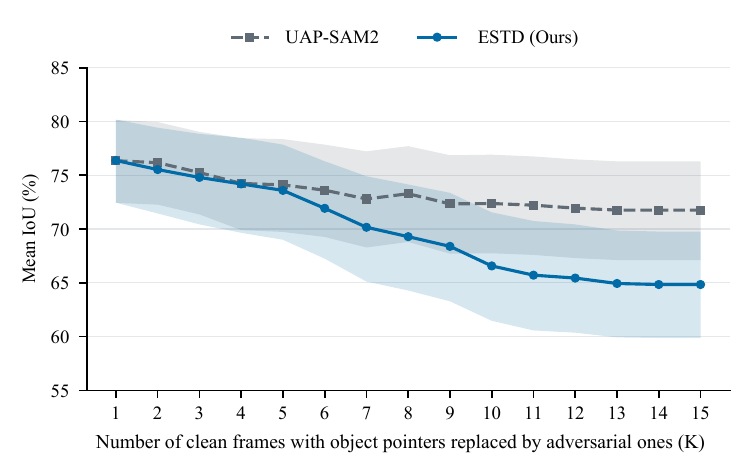}
    \caption{Effect of object-pointer replacement on video
    segmentation. The horizontal axis denotes the number $K$
    of initial frames whose clean object pointers are replaced.
    The curves report mean IoU for pointers obtained under
    UAP-SAM2 and \name{}.}
    \label{fig:pointer_injection_main}
\end{figure}

\textbf{The Effect of Perturbation Budget $\epsilon$.}
Figure~\ref{fig:loss_ablation}(d) shows that increasing the
perturbation budget strengthens the attack. However,
the additional gains beyond $10/255$ are limited,
while larger budgets allow more visible perturbations.
We therefore choose $\epsilon=10/255$ to balance attack
effectiveness and perturbation imperceptibility.

\textbf{The Effect of Pointer Corruption on Temporal Propagation.} To further validate the impact of pointer corruption on temporal propagation, we progressively replace clean object pointers in the first $K$ frames with adversarial pointers generated by each attack, while keeping the input and other components clean. Figure~\ref{fig:pointer_injection_main} shows that segmentation performance decreases as $K$ increases, with pointers generated by \name{} causing greater degradation than those generated by UAP-SAM2. Together, the similarity analysis and pointer-replacement experiment support the effectiveness of our pointer objective in disrupting temporal information propagation.

\section{Conclusion}
We propose \name{}, an enhanced spatial and temporal disruption for universal adversarial attack on SAM2.
Our method disrupts prompt-guided spatial localization and temporal
propagation across frames by decorrelating cross-attention maps and deviating object pointers, respectively. TPA further improves the transferability.
Experiments demonstrate state-of-the-art attack performance
and stronger transferability.
These findings expose critical vulnerabilities in SAM2 and encourage
greater attention to its adversarial security within the
research community. 

%% file: llm_usage.tex
\section*{LLM Usage Statement}
We used DeepSeek-V4.1-Flash to assist with language polishing
and visualization.
It was also used to assist with LaTeX formatting
and layout troubleshooting.
Generative AI was not used to formulate the proposed
method, design the experiments, synthesize experimental
datasets, generate or alter experimental results, or
derive scientific conclusions.
All AI-assisted text was reviewed for consistency with the authors' intended meaning, and AI-assisted code was inspected and tested by the authors. We take
responsibility for the final content of this work, including all text,
claims, code, and artifacts produced with the aid of generative AI.

%% file: supplementary_body.tex
\section*{Contents}
{\small
\begin{tabular}{@{}p{0.89\linewidth}r@{}}
\hyperref[app:environment]{\ref*{app:environment}~Experimental Environment}
& \pageref*{app:environment}\\[3pt]

\hyperref[app:ethics]{\ref*{app:ethics}~Ethical Considerations}
& \pageref*{app:ethics}\\[3pt]

\hyperref[app:supplementary_experiments]{\ref*{app:supplementary_experiments}~Supplementary Experimental Details}
& \pageref*{app:supplementary_experiments}\\[3pt]

\hyperref[app:datasets]{\ref*{app:datasets}~Datasets and Evaluation Protocol}
& \pageref*{app:datasets}\\[3pt]

\hyperref[app:metrics]{\ref*{app:metrics}~Evaluation Metrics}
& \pageref*{app:metrics}\\[3pt]

\hyperref[app:baseline_details]{\ref*{app:baseline_details}~Baseline Objective Definitions}
& \pageref*{app:baseline_details}\\[3pt]

\hyperref[app:tpa_transfer]{\ref*{app:tpa_transfer}~Effect of TPA on Transferability}
& \pageref*{app:tpa_transfer}\\[3pt]

\hyperref[app:more_visualizations]{\ref*{app:more_visualizations}~More Visualization Cases}
& \pageref*{app:more_visualizations}\\[3pt]

\end{tabular}
}
\medskip

\section{Experimental Environment}
\label{app:environment}

\name{} is implemented on an instance running
Ubuntu 22.04.3 LTS with an AMD EPYC 7T83 CPU.
The instance reports 503 GiB of system memory and one
NVIDIA GeForce RTX 4090 GPU. Our implementation uses
Python 3.11.10, PyTorch 2.4.0, and CUDA 12.1.
Our code will be publicly available soon.

\section{Ethical Considerations}
\label{app:ethics}

This work uses adversarial perturbations as a diagnostic tool
to assess the robustness of SAM2. Our goal is to understand
how perturbations affect spatial localization and temporal
propagation, and to inform the development of more robust
segmentation models.

\section{Supplementary Experimental Details}
\label{app:supplementary_experiments}
\label{app:experimental_settings}

\subsection{Datasets and Evaluation Protocol}
\label{app:datasets}
For each dataset, we randomly select 100 videos from the training split for perturbation optimization and up to 100 videos from the evaluation split for segmentation evaluation. If either split contains fewer than 100 videos, we use all available videos in that split. In both splits, we sample up to 15 frames from each selected video at regular intervals. The training and evaluation sets are separate at the video level. To ensure a fair comparison, all methods use the same sampled videos and frames and follow the same evaluation protocol.

\begin{itemize}
    \item \textbf{YouTube-VOS 2018}~\citep{youtube}:
    A large-scale video object segmentation dataset collected
    from real-world YouTube footage. The 2018 release contains
    3,471 training, 474 validation, and 508 test videos, with
    65 categories in the training split.

    \item \textbf{DAVIS 2017}~\citep{DAVIS}:
    A widely adopted video object segmentation benchmark with
    dense pixel-level annotations for diverse targets, including
    humans, animals, and general objects. Its precise object
    boundary annotations support multi-object segmentation
    and tracking evaluation.

    \item \textbf{MOSE}~\citep{mose}:
    A challenging video object segmentation benchmark emphasizing
    crowded scenes, occlusions, and object disappearance and
    reappearance. It contains 2,149 videos and 5,200 objects
    from 36 categories.
\end{itemize}

\subsection{Evaluation Metrics}
\label{app:metrics}

We use mean Intersection over Union (mIoU) as the primary metric
to evaluate segmentation performance, following the compared
baseline methods. For a predicted mask $\widehat{M}$ and its
ground-truth mask $M$, IoU measures the ratio between their
intersection and union:
\begin{equation}
\label{eq:app_iou}
    \operatorname{IoU}(\widehat{M},M)
    =
    \frac{|\widehat{M}\cap M|}
         {|\widehat{M}\cup M|}.
\end{equation}
mIoU averages IoU values over the evaluated samples.
Higher mIoU indicates better segmentation quality.
For adversarial evaluation, we report mIoU under adversarial
perturbations, where lower values indicate stronger attacks.

\begin{figure*}[!htbp]
    \centering
    \includegraphics[width=\textwidth]{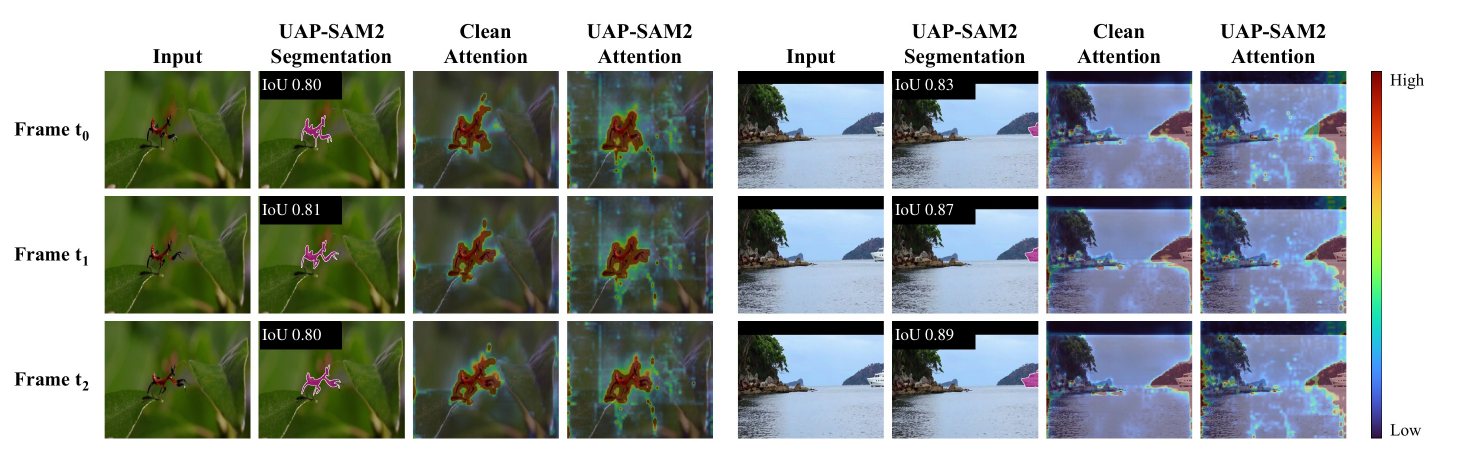}
    \par\vspace{4pt}
    \includegraphics[width=\textwidth]{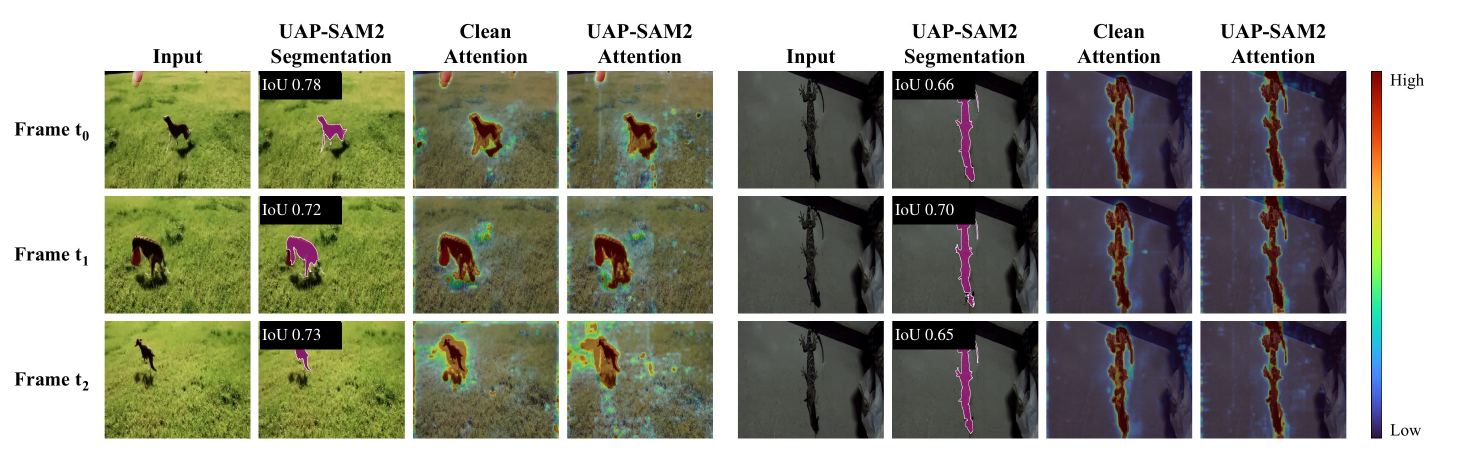}
    \par\vspace{4pt}
    \includegraphics[width=\textwidth]{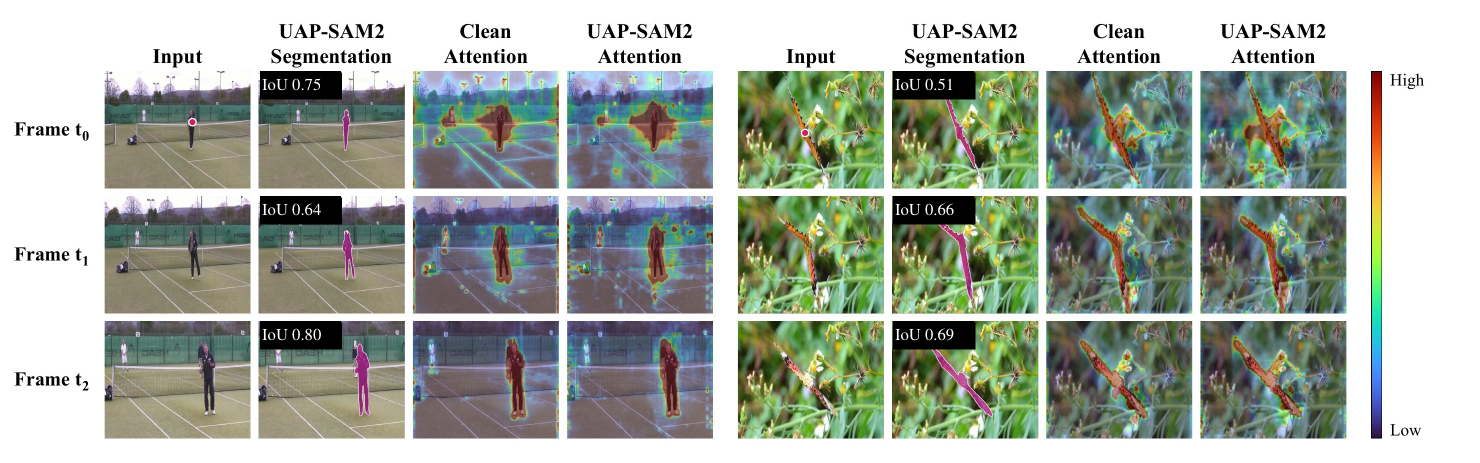}
    \caption{Additional cases of target-focused attention and
    preserved segmentation under UAP-SAM2.}
    \label{fig:more_attn}
\end{figure*}

\subsection{Baseline Objective Definitions}
\label{app:baseline_details}

We specify the three retained baseline components using the
scalar expressions used for perturbation learning.

\noindent\textbf{Semantic objective.}
The semantic objective promotes foreground erasure and
background enhancement to degrade segmentation.
Let $\mathbf{s}$ denote the mask logits and
$\mathbf{m}=\mathbb{I}[\mathbf{s}>\tau_{\mathrm{mask}}]$
the thresholded foreground mask.
Using the elementwise logit energy
$\ell(u,y)=\log(1+\exp(u))-yu$, we define
\begin{equation}
\label{eq:baseline_semantic}
\begin{aligned}
\mathcal{L}_{\mathrm{sa}}
&=\operatorname{mean}
  \ell(\mathbf{m}\odot\mathbf{s},-\mathbf{1})\\
&\quad-\eta\operatorname{mean}
  \ell((\mathbf{1}-\mathbf{m})\odot
       (\mathbf{1}-\mathbf{s}),-\mathbf{1}),
\end{aligned}
\end{equation}
where $\odot$ denotes elementwise multiplication and
$\operatorname{mean}$ averages over output elements.
The two terms encourage foreground erasure and background
enhancement.

\medskip
\noindent\textbf{Feature objective.}
The feature objective shifts adversarial representations away
from clean features and toward a reference sampled from another
video. Let $\mathbf{f}$ denote the flattened adversarial image
feature, $\overline{\mathbf{f}}$ the clean feature prototype,
and $\mathbf{f}_{\mathrm{ref}}$ the reference feature.
The objective is defined as
\begin{equation}
\label{eq:baseline_feature}
\mathcal{L}_{\mathrm{fa}}
=
\frac{
\langle\mathbf{f},\overline{\mathbf{f}}\rangle
-
\langle\mathbf{f},\mathbf{f}_{\mathrm{ref}}\rangle
}{\tau},
\qquad \tau=0.1.
\end{equation}
Here, $\langle\cdot,\cdot\rangle$ denotes the inner product.

\medskip
\noindent\textbf{Temporal feature objective.}
The temporal feature objective increases similarity between
consecutive adversarial frame features to weaken their temporal
distinctions. Let $\mathbf{F}_j$ denote the adversarial feature
map of the $j$-th processed training frame. The objective is
defined as
\begin{equation}
\label{eq:baseline_temporal}
\mathcal{L}_{\mathrm{ma},j}
=
-\frac{1}{H'W'}
\sum_{h=1}^{H'}
\sum_{w=1}^{W'}
\operatorname{cos}\!\left(
\operatorname{sg}(\mathbf{F}_{j-1,:,h,w}),
\mathbf{F}_{j,:,h,w}
\right).
\end{equation}
Here, $H'$ and $W'$ are the feature-map dimensions,
and $\operatorname{cos}(\cdot,\cdot)$ computes cosine similarity
over channels.

\section{Effect of TPA on Transferability}
\label{app:tpa_transfer}
To isolate the contribution of TPA, we compare \name{} with
a variant that omits TPA and retains all other objectives.
Table~\ref{tab:tpa_ablation} reports mIoU for cross-model
and cross-dataset transfer. Adding TPA lowers mIoU from
33.10\% to 32.22\% in cross-model transfer and from 30.54\%
to 25.62\% in cross-dataset transfer. These reductions show that
TPA improves the transfer performance of \name{} in both
evaluated settings.
\begin{table}[t]
    \centering
    \caption{Ablation of TPA in cross-model and cross-dataset
    transfer. Lower mIoU (\%) indicates a stronger attack.}
    \label{tab:tpa_ablation}
    \setlength{\tabcolsep}{3pt}
    \begin{tabular}{lcc}
        \toprule
        \textbf{Setting} & \textbf{Cross-model} & \textbf{Cross-dataset} \\
        \midrule
        w/o TPA       & 33.10          & 30.54          \\
        w/ TPA (Ours) & \textbf{32.22} & \textbf{25.62} \\
        \bottomrule
    \end{tabular}
\end{table}

\section{More Visualization Cases}
\label{app:more_visualizations}
\label{app:attention_cases}

Figure~\ref{fig:more_attn} provides additional examples showing
that attention still focuses on the prompted object under
UAP-SAM2.

\begin{figure*}[!htbp]
    \centering
    \includegraphics[width=\textwidth]{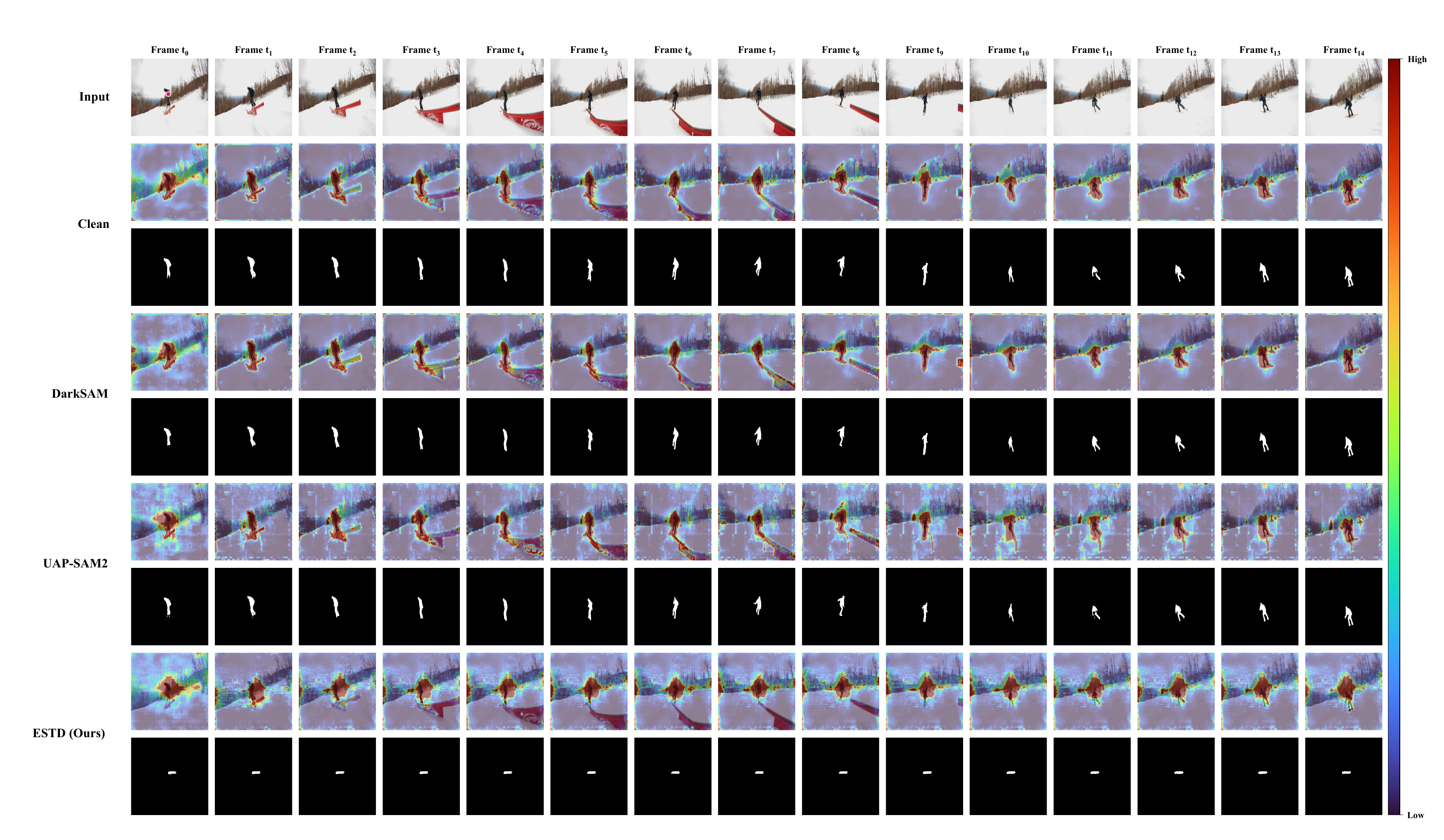}
    \includegraphics[width=\textwidth]{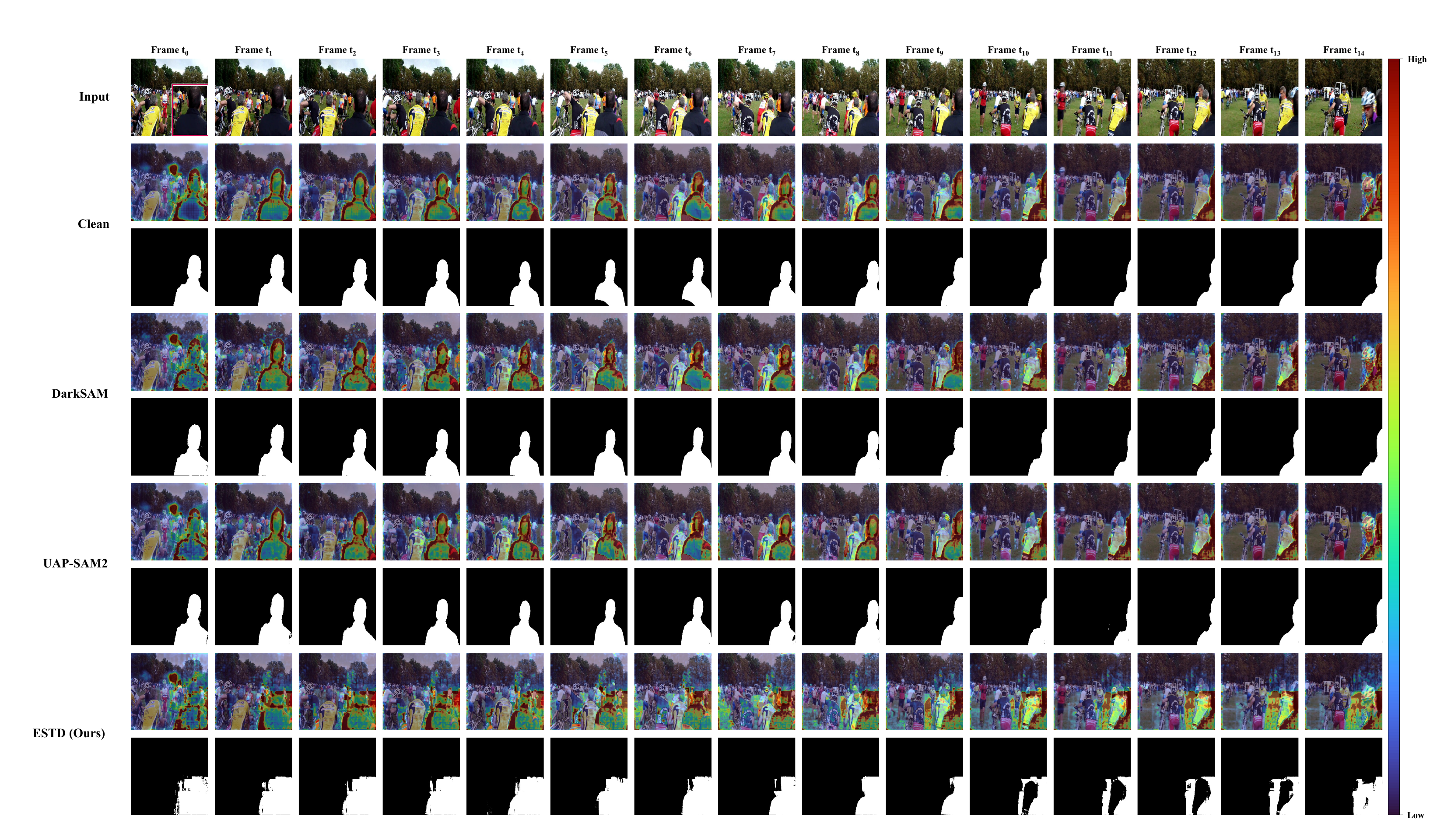}
    \caption{Segmentation results of our method and baselines across 15 sampled frames from each video.}
    \label{fig:video_progress_seg}
\end{figure*}

Figure~\ref{fig:video_progress_seg} further visualizes the segmentation
results of our method and baselines across 15 sampled frames from each video.

%% file: references.bib
@inproceedings{ravi2025sam,
  title={Sam 2: Segment anything in images and videos},
  author={Ravi, Nikhila and Gabeur, Valentin and Hu, Yuan-Ting and Hu, Ronghang and Ryali, Chaitanya and Ma, Tengyu and Khedr, Haitham and R{\"a}dle, Roman and Rolland, Chloe and Gustafson, Laura and others},
  booktitle={International Conference on Learning Representations},
  year={2025}
}

@article{xu2025samite,
  title={Samite: Position prompted sam2 with calibrated memory for visual object tracking},
  author={Xu, Qianxiong and Zhu, Lanyun and Liu, Chenxi and Lin, Guosheng and Long, Cheng and Li, Ziyue and Zhao, Rui},
  journal={arXiv preprint arXiv:2507.21732},
  year={2025}
}

@article{yin2025improvement,
  title={Improvement of SAM2 algorithm based on Kalman filtering for long-term video object segmentation},
  author={Yin, Jun and Wu, Fei and Su, Hao and Huang, Peng and Qixuan, Yuetong},
  journal={Sensors},
  volume={25},
  number={13},
  pages={4199},
  year={2025},
  publisher={MDPI}
}

@inproceedings{SAM,
  title={Segment anything},
  author={Kirillov, Alexander and Mintun, Eric and Ravi, Nikhila and Mao, Hanzi and Rolland, Chloe and Gustafson, Laura and Xiao, Tete and Whitehead, Spencer and Berg, Alexander C and Lo, Wan-Yen and others},
  booktitle={Proceedings of the IEEE/CVF international conference on computer vision},
  pages={4015--4026},
  year={2023}
}

@article{SAM3,
  title={SAM 3: Segment anything with concepts},
  author={Carion, Nicolas and Gustafson, Laura and Hu, Yuan-Ting and Debnath, Shoubhik and Hu, Ronghang and Suris, Didac and Ryali, Chaitanya and Alwala, Kalyan Vasudev and Khedr, Haitham and Huang, Andrew and others},
  journal={arXiv preprint arXiv:2511.16719},
  year={2025}
}

@article{medicalSAM,
  title={Segment anything in medical images},
  author={Ma, Jun and He, Yuting and Li, Feifei and Han, Lin and You, Chenyu and Wang, Bo},
  journal={Nature communications},
  volume={15},
  number={1},
  pages={654},
  year={2024},
  publisher={Nature Publishing Group UK London}
}

@article{bioSAM,
  title={Biomedical {SAM 2}: Segment Anything in Biomedical Images and Videos},
  author={Yan, Zhiling and Sun, Weixiang and Zhou, Rong and Yuan, Zhengqing and Zhang, Kai and Li, Yiwei and Liu, Tianming and Li, Quanzheng and Li, Xiang and He, Lifang and others},
  journal={arXiv preprint arXiv:2408.03286},
  year={2024}
}

@inproceedings{sam2long,
  title={Sam2long: Enhancing sam 2 for long video segmentation with a training-free memory tree},
  author={Ding, Shuangrui and Qian, Rui and Dong, Xiaoyi and Zhang, Pan and Zang, Yuhang and Cao, Yuhang and Guo, Yuwei and Lin, Dahua and Wang, Jiaqi},
  booktitle={Proceedings of the IEEE/CVF International Conference on Computer Vision},
  pages={13614--13624},
  year={2025}
}

@article{comprehensive,
  title={Sam2 for image and video segmentation: A comprehensive survey},
  author={Zhang, Jiaxing and Tang, Hao},
  journal={arXiv preprint arXiv:2503.12781},
  year={2025}
}

@article{attacksam,
  title={{Attack-SAM}: Towards Attacking Segment Anything Model With Adversarial Examples},
  author={Zhang, Chenshuang and Zhang, Chaoning and Kang, Taegoo and Kim, Donghun and Bae, Sung-Ho and Kweon, In So},
  journal={arXiv preprint arXiv:2305.00866},
  year={2023}
}

@article{darksam,
  title={Darksam: Fooling segment anything model to segment nothing},
  author={Zhou, Ziqi and Song, Yufei and Li, Minghui and Hu, Shengshan and Wang, Xianlong and Zhang, Leo Yu and Yao, Dezhong and Jin, Hai},
  journal={Advances in Neural Information Processing Systems},
  volume={37},
  pages={49859--49880},
  year={2024}
}

@article{rga,
  title={Region-guided attack on the segment anything model},
  author={Liu, Xiaoliang and Shen, Furao and Zhao, Jian},
  journal={Neural Networks},
  pages={108058},
  year={2026},
  volume={193},
  doi={10.1016/j.neunet.2025.108058},
  publisher={Elsevier}
}

@article{UAP-SAM2,
  title={Vanish into thin air: Cross-prompt universal adversarial attacks for sam2},
  author={Zhou, Ziqi and Hu, Yifan and Song, Yufei and Li, Zijing and Hu, Shengshan and Zhang, Leo Yu and Yao, Dezhong and Zheng, Long and Jin, Hai},
  journal={Advances in Neural Information Processing Systems},
  volume={38},
  pages={158503--158525},
  year={2025}
}

@inproceedings{robustsam,
  title={Robust SAM: on the adversarial robustness of vision foundation models},
  author={Long, Jiahuan and Xu, Zhengqin and Jiang, Tingsong and Yao, Wen and Jia, Shuai and Ma, Chao and Chen, Xiaoqian},
  booktitle={Proceedings of the AAAI Conference on Artificial Intelligence},
  volume={39},
  pages={5775--5783},
  doi={10.1609/aaai.v39i6.32616},
  year={2025}
}

@article{TPA,
  title={Transferability bound theory: Exploring relationship between adversarial transferability and flatness},
  author={Fan, Mingyuan and Li, Xiaodan and Chen, Cen and Zhou, Wenmeng and Li, Yaliang},
  journal={Advances in Neural Information Processing Systems},
  volume={37},
  pages={41882--41908},
  year={2024}
}

@article{DAVIS,
  title={The 2017 {DAVIS} Challenge on Video Object Segmentation},
  author={Pont-Tuset, Jordi and Perazzi, Federico and Caelles, Sergi and Arbel{\'a}ez, Pablo and Sorkine-Hornung, Alexander and Van Gool, Luc},
  journal={arXiv preprint arXiv:1704.00675},
  year={2017}
}

@article{youtube,
  title={{YouTube-VOS}: A Large-Scale Video Object Segmentation Benchmark},
  author={Xu, Ning and Yang, Linjie and Fan, Yuchen and Yue, Dingcheng and Liang, Yuchen and Yang, Jianchao and Huang, Thomas S.},
  journal={arXiv preprint arXiv:1809.03327},
  year={2018}
}

@inproceedings{mose,
  title={MOSE: A new dataset for video object segmentation in complex scenes},
  author={Ding, Henghui and Liu, Chang and He, Shuting and Jiang, Xudong and Torr, Philip HS and Bai, Song},
  booktitle={Proceedings of the IEEE/CVF international conference on computer vision},
  pages={20224--20234},
  year={2023}
}

@article{segment,
  title={Segment shards: Cross-prompt adversarial attacks against the segment anything model},
  author={Huang, Shize and Fan, Qianhui and Zhang, Zhaoxin and Liu, Xiaowen and Song, Guanqun and Qin, Jinzhe},
  journal={Applied Sciences},
  volume={14},
  number={8},
  pages={3312},
  year={2024},
  publisher={MDPI}
}

@inproceedings{attention,
  title={High-resolution image synthesis with latent diffusion models},
  author={Rombach, Robin and Blattmann, Andreas and Lorenz, Dominik and Esser, Patrick and Ommer, Bj{\"o}rn},
  booktitle={2022 IEEE/CVF conference on computer vision and pattern recognition (CVPR)},
  pages={10674--10685},
  year={2022},
  organization={ieee}
}

@inproceedings{esam,
  title={E-sam: Training-free segment every entity model},
  author={Zhang, Weiming and Xiao, Dingwen and Chen, Lei and Wang, Lin},
  booktitle={2025 IEEE/CVF International Conference on Computer Vision (ICCV)},
  pages={24688--24697},
  year={2025},
  organization={IEEE}
}

@article{wang2025comprehensive,
  title={Comprehensive review of segment anything model across multiple domains},
  author={Wang, Xin and Duan, Taisen and Ouyang, Ganxin and Hao, Weifeng and Mu, Lu and Zhang, Xuejun},
  journal={Digital Signal Processing},
  volume={167},
  pages={105459},
  year={2025},
  publisher={Elsevier}
}

@article{xu2026segment,
  title={Segment anything for video: A comprehensive review of video object segmentation and tracking from past to future},
  author={Xu, Guoping and Udupa, Jayaram K and Yu, Yajun and Shao, Hua-Chieh and Zhao, Songlin and Liu, Wei and Zhang, You},
  journal={Neurocomputing},
  pages={133439},
  volume={682},
  year={2026},
  publisher={Elsevier}
}

@article{hqsam2023,
  title={Segment Anything in High Quality},
  author={Ke, Lei and Ye, Mingqiao and Danelljan, Martin and Liu, Yifan and Tai, Yu-Wing and Tang, Chi-Keung and Yu, Fisher},
  journal={Advances in Neural Information Processing Systems},
  volume={36},
  pages={29914--29934},
  year={2023}
}

@inproceedings{efficientsam2024,
  title={{EfficientSAM}: Leveraged Masked Image Pretraining for Efficient Segment Anything},
  author={Xiong, Yunyang and Varadarajan, Bala and Wu, Lemeng and Xiang, Xiaoyu and Xiao, Fanyi and Zhu, Chenchen and Dai, Xiaoliang and Wang, Dilin and Sun, Fei and Iandola, Forrest and Krishnamoorthi, Raghuraman and Chandra, Vikas},
  booktitle={2024 IEEE/CVF Conference on Computer Vision and Pattern Recognition (CVPR)},
  pages={16111--16121},
  year={2024},
  organization={IEEE}
}

@inproceedings{efficienttam2025,
  title={Efficient Track Anything},
  author={Xiong, Yunyang and Zhou, Chong and Xiang, Xiaoyu and Wu, Lemeng and Zhu, Chenchen and Liu, Zechun and Suri, Saksham and Varadarajan, Balakrishnan and Akula, Ramya and Iandola, Forrest and Krishnamoorthi, Raghuraman and Soran, Bilge and Chandra, Vikas},
  booktitle={2025 IEEE/CVF International Conference on Computer Vision (ICCV)},
  pages={11513--11524},
  year={2025},
  organization={IEEE}
}

@inproceedings{dam4sam2025,
  title={A Distractor-Aware Memory for Visual Object Tracking with {SAM2}},
  author={Videnovic, Jovana and Lukezic, Alan and Kristan, Matej},
  booktitle={2025 IEEE/CVF Conference on Computer Vision and Pattern Recognition (CVPR)},
  pages={24255--24264},
  year={2025},
  organization={IEEE}
}

@inproceedings{uad2024,
  title={Unsegment Anything by Simulating Deformation},
  author={Lu, Jiahao and Yang, Xingyi and Wang, Xinchao},
  booktitle={2024 IEEE/CVF Conference on Computer Vision and Pattern Recognition (CVPR)},
  pages={24294--24304},
  year={2024},
  organization={IEEE}
}

@inproceedings{regionattack2024,
  title={Practical Region-level Attack against Segment Anything Models},
  author={Shen, Yifan and Li, Zhengyuan and Wang, Gang},
  booktitle={2024 IEEE/CVF Conference on Computer Vision and Pattern Recognition Workshops (CVPRW)},
  pages={194--203},
  year={2024},
  organization={IEEE}
}

@inproceedings{vesca2025,
  title={{SAM} Encoder Breach by Adversarial Simplicial Complex Triggers Downstream Model Failures},
  author={Qin, Yi and Wang, Rui and Huang, Tao and Xiao, Tong and Jing, Liping},
  booktitle={2025 IEEE/CVF International Conference on Computer Vision (ICCV)},
  pages={10624--10634},
  year={2025},
  organization={IEEE}
}

@inproceedings{redteam2024,
  title={Red-Teaming Segment Anything Model},
  author={Jankowski, Krzysztof and Sobieski, Bartlomiej and Kwiatkowski, Mateusz and Szulc, Jakub and Janik, Micha{\l} and Baniecki, Hubert and Biecek, Przemys{\l}aw},
  booktitle={2024 IEEE/CVF Conference on Computer Vision and Pattern Recognition Workshops (CVPRW)},
  pages={2947--2956},
  year={2024},
  organization={IEEE}
}

@article{samurai2026,
  title={{SAMURAI}: Motion-Aware Memory for Training-Free Visual Object Tracking With {SAM} 2},
  author={Yang, Cheng-Yen and Huang, Hsiang-Wei and Chai, Wenhao and Jiang, Zhongyu and Hwang, Jenq-Neng},
  journal={IEEE Transactions on Image Processing},
  volume={35},
  pages={970--982},
  year={2026},
  publisher={IEEE}
}

@article{blackboxsam2023,
  title={Black-box Targeted Adversarial Attack on Segment Anything ({SAM})},
  author={Zheng, Sheng and Zhang, Chaoning and Hao, Xinhong},
  journal={IEEE Transactions on Multimedia},
  volume={27},
  pages={1901--1913},
  year={2025},
  publisher={IEEE}
}
